\documentclass{article}

\usepackage{PRIMEarxiv}

\usepackage[utf8]{inputenc}
\usepackage[T1]{fontenc}
\usepackage{hyperref}
\usepackage{url}
\usepackage{booktabs}
\usepackage{amsfonts}
\usepackage{amsmath}
\usepackage{amssymb}
\usepackage{bm}

\usepackage{microtype}
\usepackage{fancyhdr}
\usepackage{courier}
\usepackage{graphicx}
\usepackage{pdfpages}

\usepackage{makecell}
\usepackage{array}
\usepackage{xcolor}
\usepackage{colortbl}
\definecolor{omicsbg}{HTML}{F8D7D7}
\definecolor{mribg}{HTML}{D4E6F7}
\usepackage{pifont}
\usepackage{caption}

\usepackage{algorithm}
\usepackage{algpseudocode}
\usepackage{placeins}

\usepackage[numbers,sort&compress]{natbib}
\graphicspath{{media/}}

\hypersetup{colorlinks=false}

\usepackage[most]{tcolorbox}
\definecolor{mosthead}{HTML}{9B2C2C}
\definecolor{mostbg}{HTML}{FBF1F1}
\definecolor{mostframe}{HTML}{E2B6B6}
\definecolor{mostkw}{HTML}{7A4E4E}
\definecolor{affblue}{HTML}{2F4F9F}
\newcommand{\au}[1]{\ensuremath{^{\textcolor{mosthead}{#1}}}}
\newcommand{\affitem}[2]{\par\noindent\hangindent=1.2em\hangafter=1\makebox[1.2em][l]{\textcolor{mosthead}{\bfseries #1}}#2\par\vspace{2pt}}
\renewenvironment{abstract}{%
  \begin{tcolorbox}[enhanced,colback=mostbg,colframe=mostframe,boxrule=0.6pt,arc=4pt,
    left=10pt,right=10pt,top=8pt,bottom=8pt,before skip=6pt,after skip=10pt]
  {\color{mosthead}\large\bfseries Abstract}\par\vspace{4pt}%
}{\end{tcolorbox}}
\def\keywords#1{\par\vspace{6pt}{\color{mostframe}\hrule height 0.5pt}\vspace{6pt}%
  {\def\and{\unskip, }\raggedright\noindent{\bfseries Keywords:}\enspace{\color{mostkw}\ignorespaces#1}\par}}

\newcommand{\priv}{\star}
\newcommand{\dep}{\circ}
\newcommand{\sg}{\operatorname{sg}}
\newcommand{\KL}{\operatorname{KL}}
\newcommand{\oof}{\mathrm{oof}}
\newcommand{\Lc}{\mathcal{L}}
\newcommand{\Tc}{\mathcal{T}}
\newcommand{\Dc}{\mathcal{D}}
\newcommand{\Ic}{\mathcal{I}}
\newcommand{\ind}{\mathbb{I}}
\newcommand{\best}[1]{\textbf{#1}}
\newcommand{\second}[1]{\underline{#1}}
\newcommand{\sig}[1]{$^{#1}$}

\definecolor{caseA}{HTML}{C8412E}\definecolor{caseB}{HTML}{E8951F}\definecolor{caseC}{HTML}{1B8A8F}\definecolor{caseD}{HTML}{2F5DA8}
\newcommand{\casetag}[2]{{\setlength{\fboxsep}{1.5pt}\colorbox{#1}{\textcolor{white}{\textbf{\,#2\,}}}}}

\definecolor{okgreen}{RGB}{30,120,60}
\definecolor{badred}{RGB}{163,36,59}

\newcommand{\good}{\textcolor{okgreen}{\ding{51}}}
\newcommand{\bad}{\textcolor{badred}{\ding{55}}}

\title{Learn Beyond Shortcuts, Teach With Selectivity: Multi-Omics Privileged Learning for Multitask Precision Oncology in Breast Cancer}

\begin{document}
\thispagestyle{empty}
\begin{center}
{\rmfamily\LARGE\bfseries Learn Beyond Shortcuts, Teach With Selectivity:\\[3pt]
Multi-Omics Privileged Learning for Multitask\\[3pt]
Precision Oncology in Breast Cancer\par}
\vspace{12pt}
{\large Yufeng Jiang\au{1,\ast}, Mengfan Li\au{2,\ast}, Ge Ren\au{1}, Yuanpeng Zhang\au{3}, Fan Zhang\au{1},\\[2pt]
Qingpei Lai\au{1}, Yao Lu\au{1}, Tian Li\au{1}, Xuan Zheng\au{4}, Yong Yin\au{5},\\[2pt]
Haonan Xiao\au{5}, Shuai Mu\au{6,\dagger}, Xinzhi Teng\au{1,\dagger}, Jing Cai\au{1,\dagger}\par}
\end{center}
\vspace{2pt}
{\color{mostframe}\hrule height 0.5pt}
\vspace{7pt}
{\small
\begin{minipage}[t]{0.485\textwidth}\raggedright
\affitem{1}{Department of Health Technology and Informatics, The Hong Kong Polytechnic University, Kowloon, Hong Kong SAR, China}
\affitem{2}{Department of Medical Engineering, Xijing 986 Hospital, Fourth Military Medical University, Xi'an 710054, China}
\affitem{3}{Department of Medical Informatics, Nantong University, Nantong 226019, China}
\end{minipage}\hfill
\begin{minipage}[t]{0.485\textwidth}\raggedright
\affitem{4}{Senior Department of Oncology, The Fifth Medical Center of Chinese People's Liberation Army (PLA) General Hospital, Beijing 100039, China}
\affitem{5}{Department of Radiation Oncology, Shandong Cancer Hospital and Institute, Shandong First Medical University and Shandong Academy of Medical Sciences, Taian 271000, Shandong, China}
\affitem{6}{Senior Department of Oncology, The First Medical Center of Chinese People's Liberation Army (PLA) General Hospital, Beijing 100039, China}
\end{minipage}\par}
\vspace{8pt}
{\let\thefootnote\relax\footnotetext{$^{\ast}$These authors contributed equally to this work.}%
\footnotetext{$^{\dagger}$Corresponding authors: Jing Cai (\texttt{jing.cai@polyu.edu.hk}), Xinzhi Teng (\texttt{xinzhi.x.teng@polyu.edu.hk}) and Shuai Mu (\texttt{mushuai\_yige@126.com}).}}

\begin{abstract}
Precision oncology in breast cancer relies on molecular profiling, which is costly and slow, whereas pretreatment DCE-MRI is routine yet carries only indirect molecular signals. Learning using privileged information (LUPI) can use paired multi-omics during training to improve DCE-MRI-only prediction, yet prior methods implicitly equate teacher accuracy with teachability. This gap stems from two failures in how multimodal teachers learn and teach. First, a jointly trained teacher tends to take shortcuts through a few dominant features, leaving complementary evidence under-explored. Second, existing LUPI methods transfer teacher knowledge indiscriminately and do not filter out omics-exclusive signals unrecoverable from DCE-MRI, cross-task interference, or patient-specific errors masked by in-sample optimism. We propose Multi-Omics Selective Teaching (MOST), a multitask framework built on learning broadly and teaching selectively. To learn broadly, a Saliency-Regularized Teacher (SRT) regularizes multimodal optimization with a saliency-guided consistency loss to suppress these shortcuts, so that the teacher integrates complementary multimodal evidence. To teach selectively, an Information-Bottleneck Mixture of Experts (IB-MoE) isolates DCE-MRI-predictable representations and routes them to each endpoint, while cross-fitted Semiparametric Margin-Calibrated Gating (SMG) gates supervision per patient and endpoint using held-out teacher reliability and student--teacher margins. Developed on a multi-centre US trial cohort and tested across six external cohorts spanning the United States and China, a single MOST student outperformed 14 DCE-MRI-only baselines, raising the six-endpoint mean from 0.663 for state-of-the-art CLAT to 0.793 (pathological complete response AUC 0.830 vs.\ 0.715; distant recurrence-free survival C-index 0.719 vs.\ 0.522). SRT raised the student mean score from 0.754 to 0.793, and random masking that lowered teacher accuracy on the development cohort (mean AUC 0.837 vs.\ 0.862) still raised it to 0.768, while SMG outperformed in-sample gating (0.793 vs.\ 0.733). Effective privileged distillation therefore depends on learning broadly across modalities and teaching selectively across endpoints and patients, in addition to teacher accuracy.

\end{abstract}

\section{Introduction}
\label{sec:intro}

Precision oncology in breast cancer rests on molecular characterization of the tumour. Gene expression defines the intrinsic subtype~\citep{perou2000molecular,parker2009supervised}, and multigene assays stratify the risk of recurrence~\citep{paik2004multigene,sparano2018adjuvant}. Protein expression and signalling programmes measured by reverse phase protein arrays (RPPA) relate to the response to neoadjuvant chemotherapy (NACT)~\citep{wulfkuhle2018evaluation,wolf2022redefining}. Such profiling is costly, needs adequate tissue and dedicated platforms, and takes time to return results, which limits its use in routine care.

Dynamic contrast-enhanced MRI (DCE-MRI) is more accessible than molecular profiling and is often already available before NACT. DCE-MRI covers the whole tumour non-invasively, and radiogenomic studies have linked its features to molecular subtype~\citep{grimm2016breast,grimm2020breast}. A pretreatment scan that reports subtype, pathological complete response (pCR), itself associated with long-term survival~\citep{cortazar2014pathological,spring2020pathological}, and distant recurrence-free survival (DRFS) would allow routine imaging to carry part of the clinical information provided by molecular assays. The molecular signal of DCE-MRI, however, is indirect. Computer-extracted MRI features were associated with luminal A and B subtypes but not with HER2 or basal subtypes~\citep{grimm2015computational}, and deep models separated luminal A from other subtypes with an AUC of 0.65~\citep{zhu2019deep}. A HER2-positive tumour illustrates this gap: its omics show \textit{ERBB2} amplification directly, whereas DCE-MRI reflects that biology only through downstream vascular and morphological phenotypes. Learning using privileged information (LUPI) offers a way to use paired multi-omics during training without requiring profiling at deployment: a multimodal teacher trained jointly on DCE-MRI and multi-omics guides a student that uses DCE-MRI alone~\citep{vapnik2009new,lopezpaz2016unifying,hinton2015distilling}.

Privileged distillation in medical image analysis began by matching teacher outputs and features~\citep{hu2020knowledge,chen2022learning,xing2023gradient} or by reconstructing the privileged modality~\citep{wang2025histo}. Later work organizes the transferred knowledge around biological pathways~\citep{guo2026pathway}, anatomical and between-subject relations~\citep{wang2026e2ad}, clinical priors~\citep{han2026clinical}, and information shared with or specific to the deployed modality~\citep{farndale2025trident,zhang2026disentangling}. These methods differ in what they transfer, yet most judge the teacher by its own accuracy and pass its guidance uniformly across endpoints and patients. They implicitly equate teacher accuracy with teachability, that is, how much of the teacher's knowledge a DCE-MRI-only student can actually absorb and use. In multitask privileged distillation, however, a highly accurate teacher can still be a poor guide if it learns too narrowly or transfers knowledge without selection.

Narrow learning begins inside the multimodal teacher. When paired modalities are available during training, joint optimization tends to favour the features that are easiest to exploit~\citep{peng2022balanced,wu2022characterizing,du2023unimodal}. With multi-omics at hand, dominant molecular features can satisfy the training objective before imaging signals are fully used, so that complementary multimodal evidence, particularly features accessible from DCE-MRI, remains under-explored. Such reliance acts as a \emph{shortcut}~\citep{geirhos2020shortcut}: even when the dominant features are genuine biomarkers, as \textit{ERBB2} is for HER2 status, a decision that rests on them satisfies the training objective without the evidence that a DCE-MRI-only student will need. Because the teacher achieves high accuracy either way, this narrow reliance stays hidden, yet the deployed student must predict without omics. Existing modality-balancing methods mitigate optimization imbalance when all modalities remain available at inference~\citep{peng2022balanced,wu2022characterizing}, and CLAT masks salient features to encourage broader exploration across modalities~\citep{xing2024comprehensive}, but neither constrains teacher reliance with respect to the modality the student actually deploys.

Even when a teacher draws on broad multimodal evidence, transferring it without selection causes problems at the representation and task levels. An unfiltered multimodal representation embeds omics-exclusive molecular detail that no DCE-MRI scan can recover, whereas cross-modal distillation benefits the student mainly through decisive information that both modalities share~\citep{xue2023modality}. At the same time, most privileged-information methods train one model per endpoint~\citep{xing2024comprehensive,wang2025histo,wang2026e2ad,han2026clinical}, which multiplies training and deployment cost as the number of endpoints grows. Sharing one student across endpoints instead introduces competing gradients that pull its encoder in conflicting directions, and a single distillation target then matches each endpoint poorly~\citep{ma2018modeling,yu2020gradient}.

This lack of selectivity extends to individual patients, where teacher supervision can be either unreliable or redundant. Even a teacher near its performance ceiling errs on some patients and endpoints. Reliability-aware distillation methods weight supervision by teacher confidence, uncertainty or gradient agreement~\citep{chen2022learning,wei2023mmanet,zhao2025evidence,hou2026biokd,xing2024comprehensive}, yet compute these scores on the teacher's own training data. Because a high-capacity multimodal teacher fits most training cases, in-sample optimism masks its out-of-sample errors and lets misleading supervision propagate to the student~\citep{cho2019efficacy,stanton2021does}. Teacher-only scores also ignore the student's current predictions and keep distilling heavily on patients the student already handles well.

To address these failures in how the teacher learns and transfers knowledge, we propose Multi-Omics Selective Teaching (MOST), a multitask LUPI framework built on learning broadly and teaching selectively (Fig.~\ref{fig:overview}). To learn broadly, a Saliency-Regularized Teacher (SRT) adds a saliency-guided consistency regularizer to the joint multimodal optimization to suppress such shortcuts: by masking the evidence the teacher leans on most and enforcing prediction consistency, SRT leads the teacher to integrate complementary evidence across modalities, including DCE-MRI. To teach selectively, an Information-Bottleneck Mixture of Experts (IB-MoE) determines what to teach each endpoint by filtering out omics-exclusive signals to retain DCE-MRI-predictable, endpoint-relevant components and routing them through endpoint-specific gates. Semiparametric Margin-Calibrated Gating (SMG) then determines when and how strongly to teach by scoring each patient with cross-fitted teachers that have not seen that patient; it withholds supervision where the held-out teacher errs and scales guidance by student--teacher margins, so that guidance is strongest where the student still lags behind. At inference, a single MOST student predicts six clinical endpoints from DCE-MRI alone.

We developed MOST on the I-SPY2 trial and evaluated it on six test sets from ACRIN 6698, I-SPY1 and four private datasets from three hospitals in China. A single MOST student outperformed 14 DCE-MRI-only baselines, including radiomics, foundation encoders~\citep{xu2025generalizable,ma2024segment,wang2023sammed3d} and distillation methods such as CRD~\citep{tian2020contrastive}, HKD~\citep{chen2019learning} and the state-of-the-art CLAT~\citep{xing2024comprehensive}. The ablations further showed that enforcing broad learning improved student performance even when the teacher's accuracy on the development cohort remained unchanged. The case studies showed atypical molecular profiles on which a held-out multimodal teacher erred and the student trained with selective guidance did not. Control experiments with label-only students of the same architecture, a self-distilled DCE-MRI-only teacher and permuted omics attributed most of the gain to the paired omics rather than to the architecture, multitask learning or self-distillation. Our contributions are threefold:
\begin{itemize}
  \item \textbf{Teachability gap in LUPI.} We show that teacher accuracy does not guarantee teachability in multitask privileged distillation, and trace this gap to two failures: reliance on dominant features when multimodal teachers learn, and indiscriminate transfer of unrecoverable signals, across conflicting endpoints and with optimistic in-sample patient weights.
  \item \textbf{The MOST framework.} We propose MOST to pair broad multimodal learning with selective transfer: SRT uses saliency-guided consistency to broaden teacher evidence toward DCE-MRI, IB-MoE extracts DCE-MRI-predictable, endpoint-specific knowledge for a single multitask student, and SMG gates supervision per patient and endpoint using held-out teacher reliability and student--teacher margins.
  \item \textbf{Multi-centre multitask validation.} Across seven cohorts and six endpoints spanning molecular subtype, treatment response and survival, a single MOST student outperforms radiomics, foundation-model and distillation baselines (six-endpoint mean 0.793 against at most 0.663), and ablation, control and case studies examine the contribution of each module and of the paired omics.
\end{itemize}

\section{Related Work}
\label{sec:related}

\subsection{Knowledge distillation}
Knowledge distillation trains a student to reproduce the predictions of a teacher~\citep{hinton2015distilling}, with signals that range from soft labels to intermediate features~\citep{romero2015fitnets}, sample relations~\citep{park2019relational,tung2019similarity} and contrastive objectives~\citep{tian2020contrastive}, and with learned choices of what and where to transfer~\citep{jang2019learning}. Generalized distillation unifies distillation with LUPI: a teacher trained on privileged inputs produces soft targets for a student restricted to deployable inputs~\citep{vapnik2009new,lopezpaz2016unifying}, as in early transfer from RGB to depth~\citep{gupta2016cross,hoffman2016learning}. These methods decide how to transfer what the teacher has learned. MOST also shapes how the teacher learns: it encourages the teacher to learn broadly across modalities, so that its knowledge suits the deployed modality before any transfer.

\subsection{Learning using privileged information in medical imaging}
Privileged distillation has distilled multi-sequence MRI into single-sequence segmentation~\citep{hu2020knowledge,chen2022learning} and pathology--genomics teachers into pathology students for glioma grading~\citep{xing2023gradient,xing2024comprehensive}. For cancer prognosis, privileged genomic information has been learned through cross-modal reconstruction of genomic profiles from pathology~\citep{wang2025histo}. Other studies teach chest X-ray models with CT pulmonary angiography~\citep{cahan2025cross}, ultrasound and MRI models with pathology~\citep{zou2026ultrasound,shen2026foundation}, CT models with MRI~\citep{han2026clinical} and MRI models with PET~\citep{wang2026e2ad}, and structure the transferred knowledge by pathways~\citep{guo2026pathway}, anatomical relations~\citep{wang2026e2ad} or clinical priors~\citep{han2026clinical}. For breast cancer response, multimodal fusion has been built to tolerate a missing imaging modality~\citep{gao2024explainable}. These methods share two assumptions: the knowledge to transfer is fixed once the teacher is trained, and it is transferred indiscriminately to every endpoint and patient, usually with one model per endpoint. MOST relaxes both. SRT broadens what the teacher learns, while IB-MoE and SMG selectively determine what one multitask student receives for each endpoint and patient.

\subsection{Modality imbalance and knowledge decomposition}
Joint multimodal training tends to rely on the modality that learns fastest. OGM-GE~\citep{peng2022balanced}, the greedy learner hypothesis~\citep{wu2022characterizing}, PMR~\citep{fan2023pmr} and UMT~\citep{du2023unimodal} rebalance the learning of each modality, and deep networks more generally favour the simplest available rule~\citep{geirhos2020shortcut,shah2020pitfalls,degrave2020ai} unless dominant features are suppressed~\citep{huang2020self}. These methods target models that keep every modality at inference and judge success by fused performance. In privileged distillation, the modality that loses the competition is often the one the student deploys, and debiasing a teacher does not automatically reach its student~\citep{cheng2025students}. Cross-modal distillation succeeds mainly through decisive features shared by both modalities~\citep{xue2023modality}, and modality imbalance is a main cause of its failure~\citep{huo2024c2kd}. Decomposition methods therefore separate shared from modality-specific or training-only information~\citep{zhang2025multimodal,zhang2026online,zhang2026disentangling,farndale2025trident}, but they leave unchanged the decision that the teacher has formed. CLAT masks salient features so that the teacher explores richer features from both modalities, and it judges the teacher by its accuracy~\citep{xing2024comprehensive}. SRT differs in target and criterion. It suppresses over-reliance on the features the teacher leans on most, so that the teacher's decision integrates broader multimodal evidence, including DCE-MRI, and it does so for every endpoint, including survival. It is judged by the teacher's reliance on DCE-MRI and by the student it produces, with teacher accuracy on the development cohort held nearly fixed. IB-MoE then isolates the part of this knowledge that DCE-MRI can predict.

\subsection{Multi-task learning}
Multi-task learning shares supervision across related endpoints~\citep{caruana1997multitask}, but task pairs differ in how much they benefit from sharing~\citep{standley2020which}. Multi-gate mixtures of experts give each task its own gate over shared experts~\citep{ma2018modeling}, gradient surgery removes conflicting components between tasks~\citep{yu2020gradient}, and the variational information bottleneck limits what enters a representation~\citep{alemi2017deep}. These tools act on a model trained from labels. In privileged distillation, the target of each endpoint is itself teacher knowledge, part of which the student cannot reach. IB-MoE joins the three tools for this case: its bottleneck keeps what DCE-MRI can predict, its gates route this knowledge to each endpoint, and its gradient refinement resolves conflicts among endpoints in one student.

\subsection{Teacher reliability in distillation}
A strong teacher is not always a good teacher~\citep{cho2019efficacy}, students often fail to match their teachers~\citep{stanton2021does}, and soft labels help partly because they approximate Bayes class probabilities~\citep{menon2021statistical}, which presumes a teacher close to correct. Table~\ref{tab:reliability} compares how existing methods set the strength of guidance. Regularization~\citep{chen2022learning}, classification or evidential uncertainty~\citep{wei2023mmanet,zhao2025evidence}, teacher--student agreement~\citep{hou2026biokd}, clinical priors~\citep{han2026clinical}, gradient agreement among knowledge sources~\citep{xing2024comprehensive} and the correctness of the teacher's argmax~\citep{mishra2026correctness} all assess the teacher on samples it was trained on, where it fits nearly every sample and the assessment is therefore optimistic. Cross-fitting scores each sample with a teacher trained without it but still guides every sample~\citep{dao2021knowledge}, and Pi-DUAL uses privileged information to separate clean from noisy labels~\citep{wang2024pidual}. Three technical gaps remain in reliability gating: errors that appear only on unseen patients go undetected, the student's own state is ignored, and the guidance is set per sample rather than per endpoint. SMG addresses all three. It judges the teacher with held-out margins for each patient and endpoint, distils only where the held-out teacher is correct, scales the weight by how far the student lags behind, and extends selective gating to the survival endpoint.

\begin{table}[t]
  \caption{How existing methods set the strength of guidance. Among the compared methods, SMG is the only one that combines a held-out judgement with label correctness at the level of the patient and endpoint.}
  \label{tab:reliability}
  \centering
  \small
  \resizebox{\linewidth}{!}{%
  \begin{tabular}{lllcc}
    \toprule
    Method & Signal that sets the guidance & Granularity & Held-out & Label correctness \\
    \midrule
    Cross-fitting~\citep{dao2021knowledge} & None (every sample is guided) & Sample & \good & \bad \\
    MCD~\citep{mishra2026correctness} & Correctness of the teacher's argmax & Sample & \bad & \good \\
    MMANet~\citep{wei2023mmanet} & Classification uncertainty & Sample & \bad & \bad \\
    EGTA-KD~\citep{zhao2025evidence} & Evidential uncertainty & Sample & \bad & \bad \\
    BioKD~\citep{hou2026biokd} & Teacher confidence and teacher--student agreement aggregated over training & Sample & \bad & \bad \\
    CLAT~\citep{xing2024comprehensive} & Gradient agreement among knowledge sources & Knowledge source, batch & \bad & \bad \\
    \midrule
    MOST (SMG) & Margin of a teacher that never saw the sample & Patient $\times$ endpoint & \good & \good \\
    \bottomrule
  \end{tabular}}
\end{table}

\section{Method}
\label{sec:method}
MOST distils knowledge from a multi-omics teacher into a DCE-MRI student (Fig.~\ref{fig:overview}). Section~\ref{sec:formulation} formulates the problem. Section~\ref{sec:questions} gives an overview of the framework and its architecture. Sections~\ref{sec:srt}, \ref{sec:ibmoe} and \ref{sec:crg} describe the Saliency-Regularized Teacher (SRT), the Information-Bottleneck Mixture of Experts (IB-MoE) and Semiparametric Margin-Calibrated Gating (SMG). Section~\ref{sec:training} gives the overall objective and the training procedure.

\subsection{Problem formulation}
\label{sec:formulation}
Let the paired training set be
\begin{equation}
  \Dc = \{(x_i,\, x_i^\priv,\, \mathbf{y}_i)\}_{i=1}^{n}, \qquad
  \mathbf{y}_i = \bigl(y_i^{\mathrm{sub}},\, y_i^{\mathrm{pcr}},\, (\tau_i,\delta_i)\bigr),
  \label{eq:data}
\end{equation}
where $x_i$ is the DCE-MRI input, $x_i^\priv$ the mRNA and RPPA profile, $y_i^{\mathrm{sub}}$ the labels of the four subtype endpoints (HR, HER2, the receptor four-class subtype and PAM50), $y_i^{\mathrm{pcr}}$ the pCR label, and $(\tau_i,\delta_i)$ the DRFS time and event indicator. The teacher sees both inputs and the student sees $x$ only:
\begin{equation}
  T_\phi : (x, x^\priv) \mapsto \{p_T^t\}_{t\in\Tc}, \qquad
  S_\theta : x \mapsto \{p_S^t\}_{t\in\Tc}, \qquad
  \Tc = \Tc_{\mathrm{sub}}\cup\{\mathrm{pcr}, \mathrm{drfs}\}.
  \label{eq:models}
\end{equation}
Here $\Tc_{\mathrm{sub}}=\{\mathrm{hr},\mathrm{her2},\mathrm{rec},\mathrm{pam50}\}$, so $\Tc$ holds six endpoints in three clinical families, and each endpoint has its own gate and head. We write $\mathrm{sub}$ for the subtype family as a whole.
For DRFS, $p$ denotes a risk score $r$. Subtype endpoints and pCR use cross-entropy over their $C_t$ classes, computed on the patients labelled for that endpoint, and DRFS uses the negative Cox partial log-likelihood~\citep{cox1972regression}:
\begin{equation}
  \ell_{\mathrm{ce}} = -\frac{1}{n}\sum_{i=1}^{n}\sum_{c=1}^{C_t} y_{i,c}\log p_{i,c}, \qquad
  \ell_{\mathrm{drfs}} = -\sum_{i:\,\delta_i=1}\Bigl[r_i - \log\!\!\sum_{j:\,\tau_j\ge\tau_i}\! e^{r_j}\Bigr].
  \label{eq:task}
\end{equation}
The student learns from the labels and from the teacher:
\begin{equation}
  \min_{\theta}\; \sum_{t\in\Tc}\Bigl[\,\underbrace{\Lc^t_{\mathrm{task}}(\theta)}_{\text{labels}} \;+\; \underbrace{\Lc^t_{\mathrm{guide}}(\theta;\, T)}_{\text{teacher guidance}}\,\Bigr].
  \label{eq:objective}
\end{equation}
This is generalized distillation~\citep{vapnik2009new,lopezpaz2016unifying}. The label term keeps whatever DCE-MRI-specific signal the student can find on its own. MOST changes only what enters $\Lc_{\mathrm{guide}}$.

\subsection{Overview of MOST}
\label{sec:questions}
\begin{figure}[t]
  \centering
  \includegraphics[width=\linewidth]{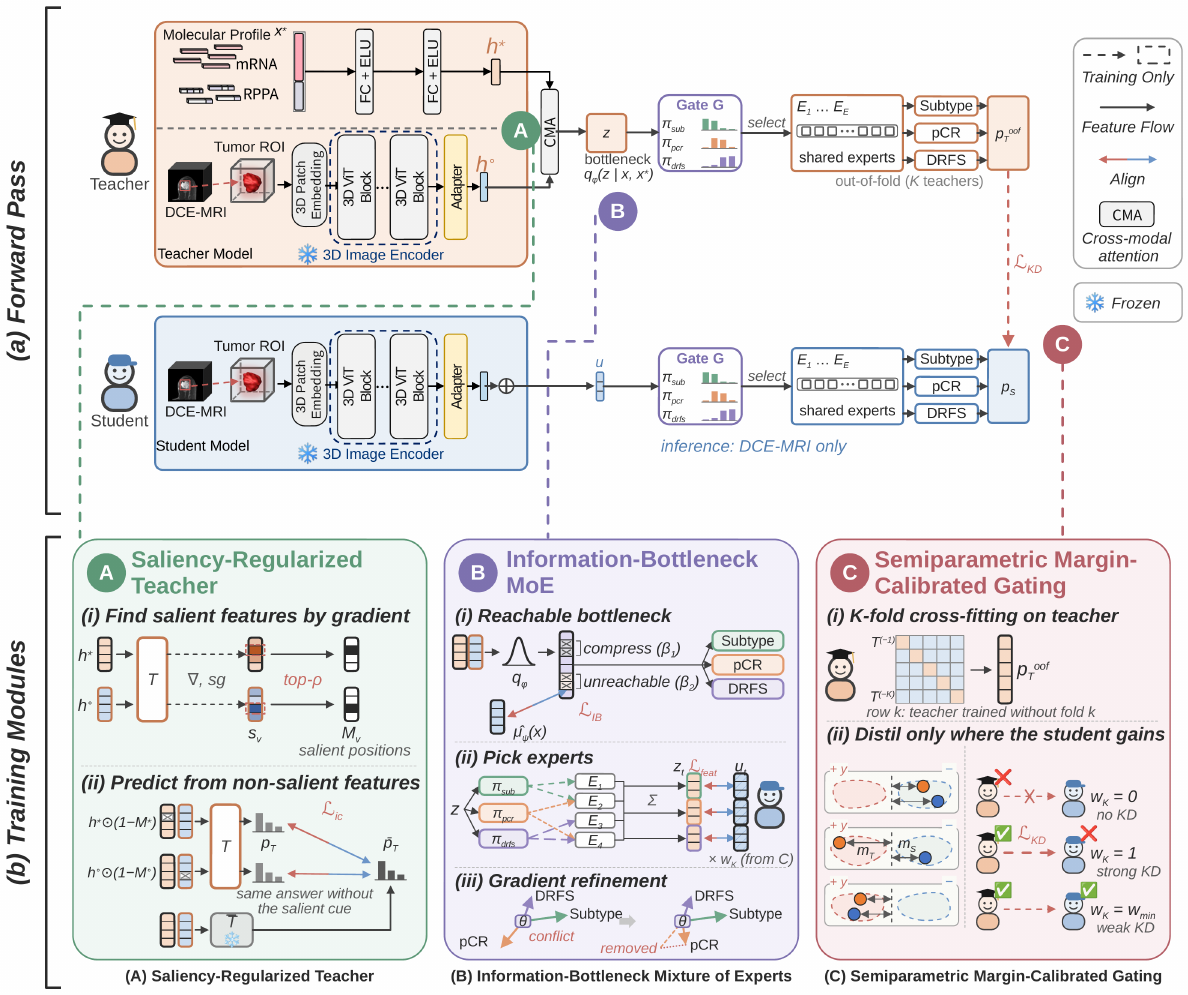}
  \caption{Overview of MOST. (a) Forward pass. The teacher fuses multi-omics and DCE-MRI features through cross-modal attention (CMA) into a bottleneck code $z$, which per-endpoint gates route to shared experts. Out-of-fold predictions $p_T^{\oof}$ come from $K$ cross-fitted teachers. The DCE-MRI branches of both the teacher and the student use a frozen 3DINO 3D ViT-L/16 encoder (24 layers) followed by a trainable Transformer adapter. The student sees DCE-MRI only and mirrors the gated expert structure. The dashed arrow $\mathcal{L}_{\mathrm{KD}}$ passes the out-of-fold predictions to the student. (b) Training modules: (A) SRT keeps the teacher from over-relying on dominant features, (B) IB-MoE keeps the part of the code that DCE-MRI can reach and the three endpoint families need, lets each endpoint gate pick its own experts and removes gradient components by which one endpoint would undo another, and (C) SMG distils only where the held-out teacher is right and the student can gain. Dashed paths are used in training only.}
  \label{fig:overview}
\end{figure}

Plain distillation sets $\Lc_{\mathrm{guide}}$ to one divergence between teacher and student outputs, summed over all patients and endpoints. It therefore transfers whatever the jointly trained teacher learned, through a single channel shared by all endpoints, for every patient. Guided by learning broadly and teaching selectively, MOST makes three decisions at the three points where knowledge changes hands (Fig.~\ref{fig:overview}). SRT acts while the teacher learns and decides \emph{what} knowledge the teacher holds (Section~\ref{sec:srt}). IB-MoE acts when that knowledge leaves the teacher and decides \emph{how} it reaches each endpoint (Section~\ref{sec:ibmoe}). SMG acts when guidance meets an individual patient and decides \emph{whether} it is given (Section~\ref{sec:crg}).

Training runs in two phases, detailed in Section~\ref{sec:training} and Algorithm~\ref{alg:most}. In phase 1, the training cohort is split into $K$ folds, and each fold teacher, trained with SRT and IB-MoE on the other folds, gives its held-out patients out-of-fold predictions $p^{\oof}_T$ and routed codes $z^{\oof}_t$. In phase 2, a single DCE-MRI student is trained on the training cohort with these signals, weighted by SMG.

In the teacher, the mRNA and RPPA profiles each pass through their own two fully connected layers with ELU activations, and the two outputs together form the privileged feature $h_\priv$. For patients without RPPA profiles, the RPPA input is set to zero and flagged by a missingness mask, the RPPA branch is skipped, and this zero-filled part is excluded from distillation. Each of the three DCE-MRI phases, cropped to the tumour region, passes through a frozen 3DINO encoder~\citep{xu2025generalizable}, a 3D ViT-L/16 with 24 Transformer layers, an embedding dimension of 1,024 and 16 attention heads, which gives 145 tokens per phase. A trainable single-layer pre-norm Transformer adapter (width 256, four heads) aggregates the 435 tokens of the three phases into the 256-dimensional deployable feature $h_\dep$. Cross-modal attention fuses the two into a stochastic bottleneck code $z$. For each endpoint, a gate selects a mixture of $E$ shared experts, and endpoint heads give the predictions. The student has the same gate, experts and heads on top of the same frozen 3DINO encoder and its own trainable adapter, which map $x$ to $u$.

\subsection{Saliency-Regularized Teacher}
\label{sec:srt}
Joint training lets the teacher rely early on the features easiest to exploit, and in our cohort these are usually omics features. Other informative features, including those of DCE-MRI, can then remain under-learned, and the student inherits a decision it cannot reproduce from imaging. To address this, SRT treats the teacher's reliance on a feature as the effect of an intervention on it, in the sense of the do-operator~\citep{pearl2009causality}. Counterfactual reasoning of this kind has removed the direct effect of a dominant modality in visual question answering~\citep{niu2021counterfactual}. SRT applies it during teacher training in three steps, as shown in Fig.~\ref{fig:modules}(A): it estimates the effect of intervening on each feature (Section~\ref{sec:srt_int}), requires the teacher's decision to survive the most influential intervention (Section~\ref{sec:srt_cons}), and measures the resulting reliance on the deployed modality (Section~\ref{sec:srt_rel}). Predictability from DCE-MRI is enforced separately, by the reachability term of IB-MoE (Section~\ref{sec:ibmoe_ib}).

\subsubsection{Saliency-guided feature intervention}
\label{sec:srt_int}
Let $h_v\in\mathbb{R}^{d_v}$ be the encoder embedding of modality $v\in\{\priv,\dep\}$, and let $\mu_v$ be its mean over the training cohort, which serves as the reference value of the intervention. An intervention on a feature set $M\subseteq\{1,\dots,d_v\}$ sets these features to their reference value, as in mean ablation:
\begin{equation}
  \mathrm{do}\bigl(h_{v,M}=\mu_{v,M}\bigr):\qquad \tilde h_v = h_v\odot(1-M) + \mu_v\odot M,
  \label{eq:do}
\end{equation}
where $M$ is also read as a binary mask. To first order, the intervention on feature $j$ changes the supervised loss by $(\mu_{v,j}-h_{v,j})\,\partial_{h_{v,j}}\sum_t\ell_t$~\citep{ancona2018towards}. Because each embedding passes through a batch normalization layer, whose running statistics centre it on the training cohort, $\mu_v=\bm{0}$, and this magnitude becomes the gradient $\times$ input saliency
\begin{equation}
  s_v = \sg\Bigl[\,\bigl|\, h_v \odot \nabla_{h_v} \textstyle\sum_t \ell_t\bigl(T(h_\priv, h_\dep),\, y^t\bigr)\bigr|\,\Bigr],
  \label{eq:saliency}
\end{equation}
where $\sg[\cdot]$ stops the gradient. Saliency is thus an estimate of the interventional effect of each feature for this patient, at the cost of one backward pass, and we recompute it at every step.

Consider interventions on a fraction $\rho$ of the features of modality $v$. The top-$\rho$ set by saliency maximizes the first-order bound $\sum_{j\in M}s_{v,j}$ on the change in loss:
\begin{equation}
  M_v^{\ast} = \arg\max_{|M|=\lceil\rho d_v\rceil}\ \sum_{j\in M} s_{v,j}
  \;=\; \ind\bigl[\, s_v \ge Q_{1-\rho}(s_v)\,\bigr],
  \label{eq:mask}
\end{equation}
where $Q_{1-\rho}$ is the $(1-\rho)$ quantile. The set changes with the patient and with the step, because the saliency does.

\subsubsection{Interventional consistency}
\label{sec:srt_cons}
Under this intervention, the teacher must keep its decision on every endpoint:
\begin{equation}
  \Lc_{\mathrm{ic}} = \sum_{v\in\{\priv,\dep\}}\sum_{t} d_t\Bigl(\sg\bigl[\bar{p}_T^t(h_\priv, h_\dep)\bigr],\; p_T^t\bigl(\mathrm{do}(h_{v,M_v^{\ast}}=\mu_{v,M_v^{\ast}}),\, h_{-v}\bigr)\Bigr).
  \label{eq:ext}
\end{equation}
Here $h_{-v}$ is the unmodified embedding of the other modality, so each term intervenes on one modality only. This is a form of counterfactual invariance~\citep{veitch2021counterfactual}, imposed against the intervention the teacher is most sensitive to rather than a random one. The divergence $d_t$ is the KL divergence for subtype and pCR and the squared error of the risk score for DRFS. The reference $\bar{p}_T$ comes from an exponential moving average (EMA) of the teacher's weights~\citep{tarvainen2017mean}. The EMA copy receives no gradients and gives the intervened teacher a stable target. The teacher objective is
\begin{equation}
  \Lc_T = \sum_t \ell_t\bigl(T(h_\priv, h_\dep),\, y^t\bigr) + \lambda_{\mathrm{ic}}\,\Lc_{\mathrm{ic}},
  \label{eq:teacher}
\end{equation}
with the routed heads of Eq.~\eqref{eq:moe}. During teacher training it is combined with the bottleneck objective of Eq.~\eqref{eq:ib} (Section~\ref{sec:training}).

\subsubsection{Reliance on the deployed modality}
\label{sec:srt_rel}
The same saliency measures what SRT is meant to change. For a modality group $g$ (mRNA, RPPA or DCE-MRI), its reliance is the share of the teacher's interventional effect that falls on it:
\begin{equation}
  R_g = \frac{1}{n}\sum_{i=1}^{n} \frac{\sum_{j\in g} s_{ij}}{\sum_{j} s_{ij}}.
  \label{eq:reliance}
\end{equation}
We judge SRT by $R_{\dep}$ and by the student it produces, with the teacher's full-input accuracy on the development cohort held nearly fixed (Section~\ref{sec:res_srt}).

\subsection{Information-Bottleneck Mixture of Experts}
\label{sec:ibmoe}
The teacher's code holds information that is redundant for the endpoints or that DCE-MRI cannot predict, and the subtype, response and survival endpoints need different parts of the rest. A single distillation target delivers all of it to every endpoint, and the endpoints' updates on shared parameters conflict. IB-MoE divides this work among three components, as shown in Fig.~\ref{fig:modules}(B). A reachable information bottleneck compresses redundant information while keeping the code predictable from DCE-MRI (Section~\ref{sec:ibmoe_ib}). Gated experts give each endpoint its own transfer route (Section~\ref{sec:ibmoe_moe}). Gradient refinement removes the conflicting components of the endpoints' updates (Section~\ref{sec:ibmoe_grad}).

\subsubsection{Reachable information bottleneck}
\label{sec:ibmoe_ib}
A stochastic bottleneck limits what passes from the fused features into $z$:
\begin{equation}
  q_\phi(z \mid x, x^\priv) = \mathcal{N}\bigl(\mu_\phi,\, \operatorname{diag}\sigma_\phi^2\bigr).
  \label{eq:bottleneck}
\end{equation}
With $x^{+}=(x,x^\priv)$, the objective we approximate is
\begin{equation*}
  \min_{z}\;\; \beta_1\, I(z; x^{+}) \;-\; I(z; y) \;+\; \beta_2\, I(z; x^\priv \mid x).
\end{equation*}
The first term compresses, the second keeps label information, and the third penalizes the part of $z$ that $x$ cannot predict. The third term follows the modality focusing hypothesis~\citep{xue2023modality}: the useful part of the teacher code is the part both modalities express. We use the variational surrogate~\citep{alemi2017deep}
\begin{equation}
  \Lc_{\mathrm{IB}} = \beta_1\,\KL\bigl(q_\phi \,\|\, \mathcal{N}(0, I)\bigr) + \beta_2\,\frac{\mathbb{E}\,\|\hat{\mu}_\psi(x) - \mu_\phi\|_2^2}{\operatorname{tr}\operatorname{Cov}(\mu_\phi)},
  \label{eq:ib}
\end{equation}
where $\hat{\mu}_\psi$ is an auxiliary regressor, a multilayer perceptron (MLP), that predicts the bottleneck mean from DCE-MRI. The $\beta_2$ term is the share of the variance of $\mu$ that $x$ cannot explain, $1-R^2$. We call it the reachability term. The normalization makes it invariant to the scale of $\mu$, so the teacher cannot lower it by shrinking the code. The label term $-I(z;y)$ is carried by the task losses in Eq.~\eqref{eq:teacher}.

\subsubsection{Endpoint-specific expert routing}
\label{sec:ibmoe_moe}
Each endpoint $t$ routes the code over $E$ shared experts $E_1,\dots,E_E$ with its own gate~\citep{ma2018modeling}:
\begin{equation}
  \pi_t(z) = \operatorname{softmax}(W_t z), \qquad
  z_t = \sum_{e=1}^{E}\pi_{t,e}(z)\, E_e(z), \qquad
  p_T^t = c_t(z_t),
  \label{eq:moe}
\end{equation}
where $c_t$ is the head of endpoint $t$. The student mirrors this routing with its own gates and experts on its feature $u=f_S(x)$, which gives the routed features $u_t=\sum_{e=1}^{E}\pi^S_{t,e}(u)\,E^S_e(u)$. These are pulled towards the routed codes $z^{\oof}_{t,i}$ of the fold teacher that did not see patient $i$, evaluated at $z=\mu$:
\begin{equation}
  \Lc^t_{\mathrm{feat}} = \frac{1}{n}\sum_{i=1}^{n} w^t_{K,i}\,\bigl\| P_t(u_{t,i}) - \sg[z^{\oof}_{t,i}]\bigr\|_2^2,
  \label{eq:feat}
\end{equation}
where $P_t$ is a linear projection from the student's expert output to the dimension of the routed teacher code and $w^t_{K,i}$ is the reliability weight from SMG (Eq.~\eqref{eq:weight}).

\subsubsection{Conflict-aware gradient refinement}
\label{sec:ibmoe_grad}
The guidance losses (Eqs.~\eqref{eq:feat}, \eqref{eq:kd} and \eqref{eq:guide}) all reach the shared experts, so their gradients meet there before each update. These endpoint gradients can pull the shared student parameters $\theta_{\mathrm{sh}}$ (the DCE-MRI adapter and the shared experts) in opposite directions. For each endpoint we compute $g_t = \nabla_{\theta_{\mathrm{sh}}}\Lc^t_{\mathrm{guide}}$, set $\tilde{g}_t=g_t$ and remove only the component that conflicts with each other endpoint~\citep{yu2020gradient}:
\begin{equation}
  \tilde{g}_t \leftarrow \tilde{g}_t - \frac{\min\bigl(0,\, \tilde{g}_t^{\top} g_k\bigr)}{\|g_k\|_2^2}\, g_k, \qquad \forall\, k\neq t.
  \label{eq:pcgrad}
\end{equation}
As in PCGrad~\citep{yu2020gradient}, the projection is applied to every pair of the six endpoints, in a random order at each step, and acts only when $\tilde{g}_t^\top g_k<0$, so endpoints that agree are left unchanged. The refined guidance gradients $\sum_t\tilde{g}_t$ are added to the gradients of the task losses to update $\theta_{\mathrm{sh}}$.

\subsection{Semiparametric Margin-Calibrated Gating}
\label{sec:crg}
A teacher trained on a few hundred patients is wrong about some of them. On its own training data the teacher still fits nearly every patient, so in-sample correctness, confidence and uncertainty all report a reliable teacher. Agreement-based weighting~\citep{xing2024comprehensive} asks instead which knowledge source to trust in a batch, and agreement among sources does not show that they agree on the right answer. SMG therefore judges the teacher on each patient with a teacher that has never seen that patient, as shown in Fig.~\ref{fig:modules}(C). It obtains held-out predictions and margins by cross-fitting (Section~\ref{sec:crg_oof}), turns them into a distillation weight for each patient and endpoint (Section~\ref{sec:crg_gate}), and extends the gate to the survival endpoint (Section~\ref{sec:crg_surv}).

\subsubsection{Cross-fitted teacher margins}
\label{sec:crg_oof}
We split $\Dc$ into $K$ folds $\Ic_1,\dots,\Ic_K$ and train one teacher per fold without that fold~\citep{dao2021knowledge}:
\begin{equation}
  p^{\oof,t}_{T,i} = T_\phi^{(-k)}(x_i, x_i^\priv), \qquad i\in\Ic_k, \qquad T_\phi^{(-k)} \text{ trained on } \Dc\setminus\Ic_k.
  \label{eq:oof}
\end{equation}
Each sample is thus scored by a teacher that never saw it. This is the cross-fitting device of semiparametric estimation~\citep{chernozhukov2018double}: the teacher acts as a nuisance model fitted on the other folds, so its in-sample optimism~\citep{efron2004estimation} does not enter the gate. SMG then calibrates the distillation weight on the margins of this held-out teacher and of the student.

A margin summarizes in one number whether a prediction is right and by how much:
\begin{equation}
  m(p; y) = \log p(y) - \max_{c\neq y}\log p(c), \qquad
  m_T = m\bigl(p_T^{\oof}; y\bigr), \qquad
  m_S = m\bigl(\sg[p_S]; y\bigr).
  \label{eq:margin}
\end{equation}
A positive margin means a correct prediction. The student margin is detached. The two margins are the inputs of the gate below: $m_T$ decides whether the teacher may guide the patient, and $m_T-m_S$ decides how strongly.

\subsubsection{Margin-calibrated distillation}
\label{sec:crg_gate}
The distillation strength $w_K\in[0,1]$ is set per sample and endpoint:
\begin{equation}
  \gamma_i^t = \ind\bigl[m^t_{T,i} > 0\bigr], \qquad
  w^t_{K,i} = \gamma_i^t\bigl[w_{\min} + (1-w_{\min})\,\ell_i^t\bigr], \qquad
  \ell_i^t = \min\Bigl(1,\, \bigl[m^t_{T,i} - m^t_{S,i}\bigr]_+ / \Delta_{\max}\Bigr).
  \label{eq:weight}
\end{equation}
When the held-out teacher is wrong, $w_K=0$ ($w_{\mathrm{wrong}}=0$; Supplementary Table~9) and the student learns from the label alone. When it is right, $w_K$ ranges from $w_{\min}$ to 1 and grows with the student's lag $\ell$. The floor $w_{\min}$ keeps the gate from closing fully on reliable samples. Decision guidance uses temperature $\kappa$~\citep{hinton2015distilling}:
\begin{equation}
  \Lc^t_{\mathrm{KD}} = \frac{1}{n}\sum_{i=1}^{n} w^t_{K,i}\,\kappa^2\,\KL\bigl(p^{\oof,t,\kappa}_{T,i} \,\big\|\, p^{t,\kappa}_{S,i}\bigr).
  \label{eq:kd}
\end{equation}

Patients that the held-out teacher misclassifies are supervised by their labels alone. A down-weighted distillation term, as in MCD~\citep{mishra2026correctness}, helps when wrong soft labels still rank related classes. HR, HER2 and pCR are binary and DRFS is a risk score, so a wrong soft label on these endpoints only pushes the student towards the error. In our sweep, a positive $w_{\mathrm{wrong}}$ lowered the binary endpoints and DRFS at every value tested and lowered every endpoint at 0.25; only PAM50, the endpoint with the most related classes, gained (by 0.017 at $w_{\mathrm{wrong}}=0.05$; Supplementary Table~9). Held-out errors also indicate where the teacher is unreliable, so for these patients the label is likely a better supervisor than teacher knowledge.

\subsubsection{Gating the survival endpoint}
\label{sec:crg_surv}
For DRFS, the margin is computed from the event probability at a landmark horizon $H$, with $\gamma=0$ for patients censored before $H$:
\begin{equation}
  p_i^H = 1 - S_0(H)^{\exp(r_i)}, \qquad
  y_i^H = \ind[\tau_i \le H,\, \delta_i = 1], \qquad
  \Lc^{\mathrm{drfs}}_{\mathrm{KD}} = \frac{1}{n}\sum_i w_{K,i}\bigl(r_{S,i} - r^{\oof}_{T,i}\bigr)^2,
  \label{eq:drfs}
\end{equation}
where $S_0$ is the baseline survival function, obtained with the Breslow estimator separately for each fold teacher on $\Dc\setminus\Ic_k$ and for the student from its own risk scores, and the risk scores of each fold teacher are centred on their training-fold mean before distillation. Because few patients have an event by $H$, the DRFS margin is taken relative to the Kaplan--Meier event rate $\pi_H$ of the training folds rather than to 0.5,
\begin{equation*}
  m^{\mathrm{drfs}} = (2y^H-1)\bigl[\operatorname{logit}(p^H) - \operatorname{logit}(\pi_H)\bigr],
\end{equation*}
so that a positive margin means that a patient with an event by $H$ was assigned a risk above this rate, or a patient without one a risk below it. Patients censored before $H$ are supervised on this endpoint by the Cox loss alone.

\subsection{Overall objective and training}
\label{sec:training}
\begin{figure}[t]
  \centering
  \includegraphics[width=\linewidth]{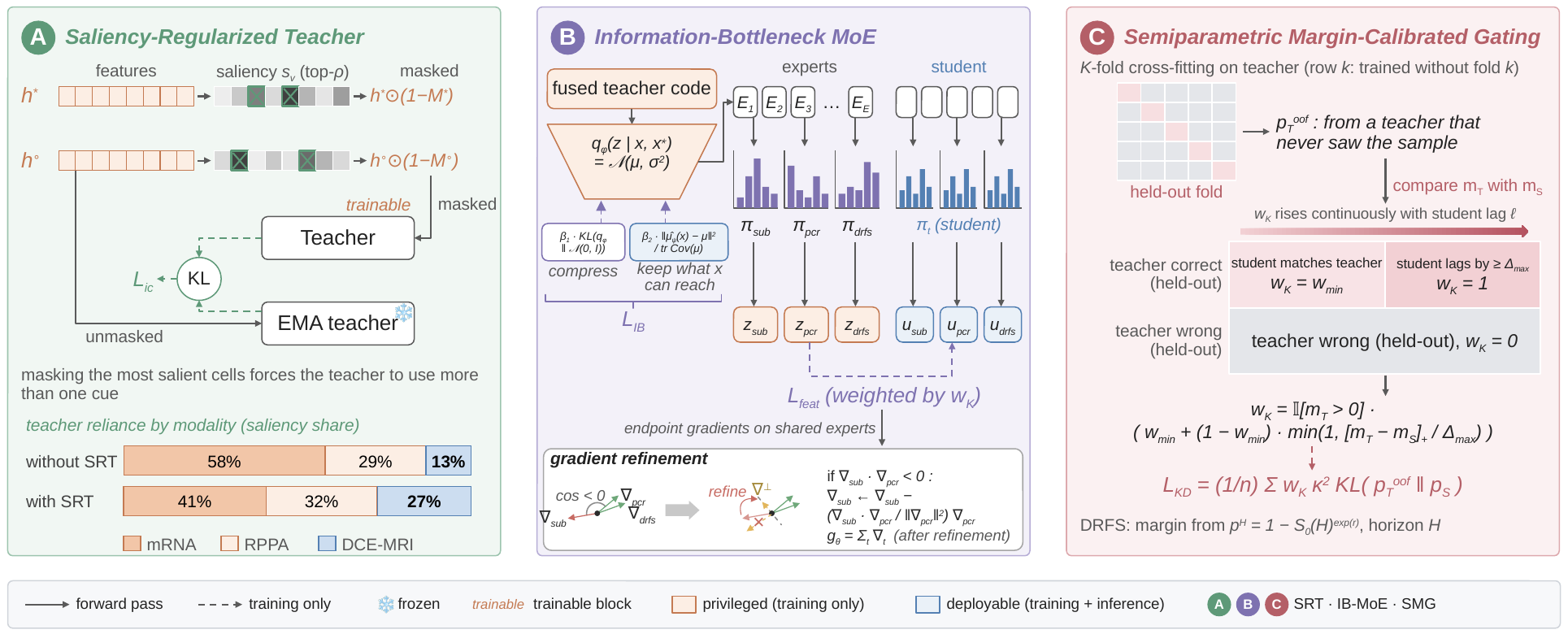}
  \caption{The three modules in detail. (A) SRT masks the top-$\rho$ salient features of one modality at a time and asks the trainable teacher to match the prediction of its EMA copy on the full input. (B) IB-MoE compresses the fused teacher code, penalizes the part DCE-MRI cannot reach, routes the code to each endpoint and, when two endpoint gradients have a negative inner product, projects out the conflicting component before the shared update. (C) SMG uses out-of-fold teachers to set a distillation weight per sample and endpoint: $w_K=0$ when the held-out teacher is wrong, and otherwise a weight that rises continuously from $w_{\min}$, when the student already matches the teacher's margin, to 1, when it lags by $\Delta_{\max}$ or more (Eq.~\eqref{eq:weight}).}
  \label{fig:modules}
\end{figure}

The guidance term combines decision and routed-feature guidance:
\begin{equation}
  \Lc^t_{\mathrm{guide}} = \alpha\,\Lc^t_{\mathrm{KD}} + \eta\,\Lc^t_{\mathrm{feat}}.
  \label{eq:guide}
\end{equation}
Training has two phases (Algorithm~\ref{alg:most}). In phase 1, each fold teacher is trained with its EMA copy:
\begin{equation}
  \phi^{(-k)} = \arg\min_{\phi}\; \Lc_T + \Lc_{\mathrm{IB}} \quad \text{on } \Dc\setminus\Ic_k.
  \label{eq:stage1}
\end{equation}
In phase 2, the student is trained with guidance gradients on $\theta_{\mathrm{sh}}$ refined by Eq.~\eqref{eq:pcgrad}:
\begin{equation}
  \theta^\star = \arg\min_{\theta}\sum_{t\in\Tc}\Bigl[\Lc^t_{\mathrm{task}}(\theta) + \Lc^t_{\mathrm{guide}}(\theta)\Bigr].
  \label{eq:stage2}
\end{equation}
Inference uses the deployable input only:
\begin{equation}
  \hat{y}^t = S^t_{\theta^\star}(x), \qquad t\in\Tc.
  \label{eq:inference}
\end{equation}
The hyper-parameters are $\rho$ and $\lambda_{\mathrm{ic}}$ for SRT; $\beta_1$, $\beta_2$ and $E$ for IB-MoE; $K$, $\kappa$, $H$, $w_{\min}$ and $\Delta_{\max}$ for SMG; and $\alpha$ and $\eta$ for the guidance term. Fig.~\ref{fig:modules} details the three modules.

\begin{algorithm}[t]
  \caption{Multi-Omics Selective Teaching (MOST)}
  \label{alg:most}
  \begin{algorithmic}[1]
    \Require $\Dc=\{(x_i, x_i^\priv, \mathbf{y}_i)\}$, folds $\Ic_1,\dots,\Ic_K$
    \For{$k = 1,\dots,K$} \Comment{Phase 1: fold teachers}
      \State Train teacher $T^{(-k)}$ on $\Dc\setminus\Ic_k$ with Eqs.~\eqref{eq:teacher} and \eqref{eq:ib}
      \For{$i \in \Ic_k$}
        \State Store $p^{\oof}_{T,i}$ and $z^{\oof}_{t,i}$ (Eqs.~\eqref{eq:oof}, \eqref{eq:moe})
      \EndFor
    \EndFor
    \State Compute gates $\gamma^t_i = \ind[m^t_{T,i}>0]$ from the out-of-fold margins (Eqs.~\eqref{eq:margin}, \eqref{eq:weight}) \Comment{Phase 2: student}
    \For{each minibatch}
      \State Compute student margins $m^t_{S,i}$ and weights $w^t_{K,i}$ (Eqs.~\eqref{eq:margin}, \eqref{eq:weight})
      \State Compute $\Lc^t_{\mathrm{task}}$ and $\Lc^t_{\mathrm{guide}}$ (Eqs.~\eqref{eq:task}, \eqref{eq:kd}--\eqref{eq:guide})
      \State Refine guidance gradients on $\theta_{\mathrm{sh}}$ (Eq.~\eqref{eq:pcgrad}); update $\theta$ (Eq.~\eqref{eq:stage2})
    \EndFor
    \State \Return student $S_\theta$ (input $x$ only)
  \end{algorithmic}
\end{algorithm}

\section{Experiments}
\label{sec:experiments}

\subsection{Data}
We collected a multi-centre dataset of 2,020 patients with invasive breast cancer who received neoadjuvant therapy before surgery, drawn from three public trial cohorts and four private cohorts. The training cohort is I-SPY2 ($n=717$), with baseline DCE-MRI and mRNA expression for all patients and RPPA profiles for 545. The test sets comprise two further public trial cohorts, ACRIN 6698 ($n=262$) and I-SPY1 ($n=162$), and four private cohorts from three hospitals in China, namely private dataset 1 (PDS1, Shandong Cancer Hospital and Institute, Shandong First Medical University and Shandong Academy of Medical Sciences), private dataset 2 (PDS2, Chinese PLA General Hospital), private dataset 3 (PDS3, an independent cohort from the same hospital as PDS1) and private dataset 4 (PDS4, the First People's Hospital of Nantong), with a total of 879 patients. ACRIN 6698 also has mRNA expression for all 262 patients and RPPA profiles for 185, but all test sets were used with DCE-MRI only. The use of the private cohorts was approved by the ethics committees of the participating hospitals (PDS1: SDTHEC202503199; PDS2: S2026-621-02; PDS3: SDTHEC202602060; PDS4: 2025-KT248-01). The same exclusion criteria were applied to all cohorts. HR status, HER2 status and pCR at surgery were taken from the clinical records of each cohort, the receptor four-class subtype was derived from HR and HER2 status, and patients without the labels required for an endpoint were excluded from that endpoint. Details are summarized in Table~\ref{tab:cohorts}.

We predicted six endpoints from baseline DCE-MRI. Four describe subtype: HR status, HER2 status, the receptor four-class subtype (HR+/HER2$-$, HR+/HER2+, HR$-$/HER2+ and triple-negative) and PAM50 intrinsic subtype. The other two are pCR at surgery and DRFS. The deployable input $x$ is the baseline DCE-MRI volume cropped to the tumour region. HR, HER2, receptor subtype and pCR were evaluated on all six test sets. PAM50 and DRFS labels are available for I-SPY2 and ACRIN 6698 only, so these two endpoints were evaluated on ACRIN 6698. In I-SPY2 and ACRIN 6698, respectively, the most common PAM50 subtype was basal-like (316 and 93 patients), followed by luminal B (159 and 61), luminal A (119 and 54), HER2-enriched (95 and 44) and normal-like (17 and 6). DRFS follow-up was available for 180 I-SPY2 patients and 59 ACRIN 6698 patients, of whom 48 and 13 had a distant recurrence. Patients without a label for an endpoint were left out of the loss and the evaluation for that endpoint.

\begin{table}[t]
  \caption{Characteristics of the training cohort and the six test sets. Values are $n$ (\%) unless stated otherwise; percentages are computed over the patients with a known label. Cohorts on a {\setlength{\fboxsep}{1pt}\colorbox{omicsbg}{red}} background have DCE-MRI, transcriptomic and RPPA data; cohorts on a {\setlength{\fboxsep}{1pt}\colorbox{mribg}{blue}} background have DCE-MRI only. PDS, private dataset.}
  \label{tab:cohorts}
  \centering
  \small
  \setlength{\tabcolsep}{4pt}
  \resizebox{\linewidth}{!}{%
  \begin{tabular}{l c cc cccc}
    \toprule
     & Training & \multicolumn{6}{c}{Test sets} \\
    \cmidrule(lr){2-2}\cmidrule(lr){3-8}
     & \cellcolor{omicsbg}I-SPY2 & \cellcolor{omicsbg}ACRIN 6698 & \cellcolor{mribg}I-SPY1 & \cellcolor{mribg}PDS1 & \cellcolor{mribg}PDS2 & \cellcolor{mribg}PDS3 & \cellcolor{mribg}PDS4 \\
    \midrule
    Source & Public trial & Public trial & Public trial & Private & Private & Private & Private \\
    Country & USA & USA & USA & China & China & China & China \\
    Data used & MRI, mRNA, RPPA & MRI & MRI & MRI & MRI & MRI & MRI \\
    Number of patients & 717 & 262 & 162 & 337 & 267 & 140 & 135 \\
    Age, years, mean (range) & 49 (24--73) & 48 (23--77) & 48 (28--69) & 49 (24--77) & 47 (21--75) & 48 (24--71) & 55 (29--79) \\
    \midrule
    \textit{HR status} &  &  &  &  &  &  &  \\
    \quad Positive & 382 (53.3) & 151 (57.6) & 72 (44.4) & 157 (46.6) & 169 (65.0) & 68 (49.6) & 84 (62.2) \\
    \quad Negative & 335 (46.7) & 111 (42.4) & 90 (55.6) & 180 (53.4) & 91 (35.0) & 69 (50.4) & 51 (37.8) \\
    \quad Unknown & 0 & 0 & 0 & 0 & 7 & 3 & 0 \\
    \addlinespace
    \textit{HER2 status} &  &  &  &  &  &  &  \\
    \quad Positive & 169 (23.6) & 73 (27.9) & 53 (32.7) & 180 (53.4) & 111 (46.8) & 73 (53.3) & 45 (33.3) \\
    \quad Negative & 548 (76.4) & 189 (72.1) & 109 (67.3) & 157 (46.6) & 126 (53.2) & 64 (46.7) & 90 (66.7) \\
    \quad Unknown & 0 & 0 & 0 & 0 & 30 & 3 & 0 \\
    \addlinespace
    \textit{Response at surgery} &  &  &  &  &  &  &  \\
    \quad pCR & 232 (32.4) & 82 (31.3) & 47 (29.0) & 148 (43.9) & 85 (35.9) & 69 (49.3) & 43 (31.9) \\
    \quad Non-pCR & 485 (67.6) & 180 (68.7) & 115 (71.0) & 189 (56.1) & 152 (64.1) & 71 (50.7) & 92 (68.1) \\
    \quad Unknown & 0 & 0 & 0 & 0 & 30 & 0 & 0 \\
    \bottomrule
  \end{tabular}}
  \par\vspace{3pt}
  \begin{minipage}{\linewidth}\footnotesize
  \textit{Note.} Sources of the private datasets: PDS1 and PDS3, Shandong Cancer Hospital and Institute, Shandong First Medical University and Shandong Academy of Medical Sciences, Taian, China; PDS2, Chinese PLA General Hospital, Beijing, China; PDS4, The First People's Hospital of Nantong, Nantong, China.
  \end{minipage}
\end{table}

\subsection{Baselines}
We compared MOST with 14 methods that use DCE-MRI alone at test time. They fall into two groups: models trained without privileged information, and distillation methods that use the multi-omics teacher during training.

The first group covers handcrafted, supervised and foundation-model features. Radiomics features were classified with logistic regression or a multilayer perceptron. ResNet-50~\citep{he2016deep} was trained from scratch or initialized from ImageNet~\citep{deng2009imagenet} weights, and the CLS token of a 3DINO encoder~\citep{xu2025generalizable} was classified with an MLP. This encoder is the frozen backbone of MOST, so this baseline shows what the backbone gives without the adapter and the multi-omics teacher. Stronger label-only variants of the same backbone, with the full MOST student architecture or with LoRA fine-tuning, are compared in Section~\ref{sec:res_sources}. We also used features from two medical foundation models, MedSAM~\citep{ma2024segment} and SAM-Med3D~\citep{wang2023sammed3d}.

The second group contains seven distillation methods, all trained with the same multi-omics teacher inputs as MOST. Vanilla KD~\citep{hinton2015distilling} matches teacher outputs, and FitNet~\citep{romero2015fitnets} matches intermediate features. Similarity-preserving KD (SP)~\citep{tung2019similarity} and relational KD (RKD)~\citep{park2019relational} transfer the relations among samples. Contrastive representation distillation (CRD)~\citep{tian2020contrastive} aligns teacher and student representations through a contrastive objective, and hierarchical KD (HKD)~\citep{chen2019learning} distils at several network stages. CLAT~\citep{xing2024comprehensive} is the closest prior method, a privileged distillation framework for medical imaging that also uses saliency masking in the teacher.

\subsection{Evaluation and implementation}
\label{sec:implementation}
\textbf{Evaluation.} We report the area under the ROC curve (AUC) for the five classification endpoints and the concordance index (C-index) for DRFS. For the receptor four-class subtype and PAM50, the AUC is the macro-averaged one-vs-rest AUC. ``Mean'' is the mean over all six endpoints, that is, the five AUCs and the DRFS C-index. HR, HER2, receptor subtype and pCR were computed on the pooled patients of the six test sets. Significance tests against MOST used paired bootstrap resampling of test patients with 1,000 resamples. We regard $p<0.05$ as significant.

\textbf{Preprocessing and augmentation.} Each DCE-MRI examination contributed the pre-contrast phase and the first two post-contrast phases, each encoded separately by the image encoder. Volumes were resampled to 1\,mm isotropic spacing, cropped to the tumour region with a margin of 10\,mm, and resized to $96\times96\times64$ voxels. Following 3DINO~\citep{xu2025generalizable}, the intensities of each phase were clipped to their 0.05th and 99.95th percentiles and linearly rescaled to $[-1,1]$. mRNA expression was $\log_2$-transformed, and mRNA and RPPA features were z-scored with the mean and SD of the training cohort. During training, we applied three augmentations to DCE-MRI, each with probability 0.5: random flipping along the left--right axis, random rotation within $\pm15^\circ$ and random intensity scaling and shifting within $\pm10\%$. In the distillation stage, the teacher and the student received the same augmented volume.

\textbf{Training.} All models were trained on four NVIDIA H800 GPUs (80\,GB each) with a total batch size of 32, AdamW (weight decay 0.05), a cosine learning-rate schedule with 10 warm-up epochs and mixed precision. Training has two stages. In the first stage, $K=5$ fold teachers were trained with cross-fitting on the training cohort, each on $K-1$ folds, with a learning rate of $1\times10^{-4}$ for 200 epochs. A teacher trained in the same way on all of I-SPY2 scored the ACRIN 6698 patients in Table~\ref{tab:srt} and Table~\ref{tab:cases}. In the second stage, the teachers were frozen and the student was trained by distillation with a learning rate of $2\times10^{-4}$ for 150 epochs. For the analyses of individual training patients (Fig.~\ref{fig:srt}c,d), $K$ fold students were trained in the same way, each on $K-1$ folds, so that every training patient was scored by a student that had not seen it. The hyper-parameters were $\rho=0.2$ and $\lambda_{\mathrm{ic}}=1$ for SRT; $\beta_1=10^{-3}$, $\beta_2=0.1$, $d_z=64$ and $E=8$ for IB-MoE; $\alpha=1$ and $\eta=0.5$ for the guidance loss; and $K=5$, $w_{\min}=0.25$, $\Delta_{\max}=2$, $\kappa=2$ and $H=3$ years for SMG. Supplementary Table~1 lists them with the ranges tested, and Supplementary Note~1 reports the sensitivity to each.

\subsection{Ablation design}
\label{sec:ablation_design}
The ablation has three levels. At the module level, we trained all eight combinations of SRT, IB-MoE and SMG in a full factorial design. Removing SRT trains the teacher with its task losses alone. Removing IB-MoE distils the full teacher features through a single shared head, without bottleneck, endpoint gates or gradient refinement. Removing SMG sets $w_K=1$ for every patient and endpoint. The configuration without any module is vanilla KD with the same teacher inputs, student backbone and training schedule. The factorial design gives the effect of each module alone and in the presence of the others, so an overlap between two modules can be told apart from a module that adds little. At the component level, we removed one part of IB-MoE at a time with SRT and SMG in place: the bottleneck, the endpoint gates, the reachability term ($\beta_2=0$) and gradient refinement. At the design level, each module is kept and one of its choices is varied: saliency against random masking for SRT, the weight $\beta_2$ for IB-MoE, and the source of the correctness judgement, $w_{\min}$ and $K$ for SMG. All configurations used the same folds and test sets, and their differences from MOST were tested by bootstrap as above. Table~\ref{tab:ablation} reports the first two levels and Sections~\ref{sec:res_srt}--\ref{sec:res_crg} the third.

\textbf{Control experiments.} To separate the contribution of the paired omics from those of the student architecture, multitask learning and self-distillation, we trained three groups of controls with the same folds, schedule and test sets. (i) \emph{Label-only students.} These have no teacher. A single-task version trains one model per endpoint on the frozen 3DINO encoder and adapter; a multitask version adds the endpoint gates, shared experts and gradient refinement of the MOST student. As the strongest DCE-MRI-only supervised model, we also fine-tuned 3DINO with low-rank adaptation (LoRA)~\citep{hu2022lora} on DCE-MRI alone, with rank 8 on the last 12 of its 24 transformer layers and the same gates, experts and heads. (ii) \emph{Self-distillation.} The LoRA-tuned model served as a DCE-MRI-only teacher, cross-fitted over the same $K$ folds. It was distilled either by cross-fitted vanilla KD~\citep{dao2021knowledge} or by the full MOST pipeline; in the latter, SRT masks salient DCE-MRI features only, and the reachability term is dropped because the teacher sees only $x$. (iii) \emph{Permuted pairing.} Within each training fold, the omics profiles were permuted across patients, either at random or within strata defined by the receptor four-class subtype and pCR, and the full MOST pipeline was trained on the permuted pairs. A random permutation removes the patient-level and label-level information that the omics carry about each image, whereas a stratified permutation keeps the information on these two labels and removes what is specific to each patient. The held-out patients of each fold were permuted in the same way before the fold teacher scored them.

\section{Results}
\label{sec:results}

\subsection{Comparison with DCE-MRI-only methods}
\label{sec:res_main}
Table~\ref{tab:main} compares MOST with 14 DCE-MRI-only methods. MOST reached a mean of 0.793 over the six endpoints and had the highest value on every endpoint.

\textbf{Methods without privileged information.} Without distillation, the mean ranged from 0.476 to 0.596. Radiomics with logistic regression gave the highest mean in this group (0.596) and, with radiomics and an MLP, the second-highest PAM50 AUC of all methods (0.625). The two ResNet-50 variants stayed close to chance (0.476 and 0.501), so pretraining on natural images added little for DCE-MRI. The foundation encoders did better: MedSAM and SAM-Med3D reached 0.571 and 0.570, and the 3DINO features 0.535. Their DRFS C-index stayed near chance, between 0.492 and 0.514.

\textbf{Distillation methods.} Training with the multi-omics teacher raised the mean to 0.605--0.663. Every distillation method exceeded all methods without privileged information, which suggests that the omics profiles help the DCE-MRI student even under plain distillation. Matching features (FitNet, 0.605) or sample relations (SP, 0.615; RKD, 0.617) did not improve on vanilla KD (0.622), whereas contrastive (CRD, 0.647), multi-stage (HKD, 0.636) and saliency-based distillation (CLAT, 0.663) did. Against CLAT, the state-of-the-art method, MOST gained 0.080 on HR, 0.081 on HER2, 0.159 on the receptor four-class subtype, 0.150 on PAM50 and 0.115 on pCR. These gains were significant on all six endpoints, as were those over every other method. The largest margin was in DRFS. The comparison methods reached C-indices between 0.483 and 0.522, whereas MOST reached 0.719. DRFS was evaluated on ACRIN 6698 only (59 patients with follow-up, 13 events), which widens its confidence intervals, and the gain of 0.197 over CLAT was significant at $p<0.05$.

\begin{table}[tbp]
  \caption{Comparison with methods that use DCE-MRI alone at test time. DCE-MRI and Privileged mark the inputs used in training: \good{} used, \bad{} not used. Highest value in bold and second highest underlined. Significance against MOST by bootstrap: $^{*}p<0.05$, $^{**}p<0.01$, $^{***}p<0.001$. AUC for subtype and pCR; C-index for DRFS. Mean is the mean over the six endpoints.}
  \label{tab:main}
  \centering
  \small
  \setlength{\tabcolsep}{4pt}
  \resizebox{\linewidth}{!}{%
  \begin{tabular}{lcc ccccccc}
    \toprule
    Method & DCE-MRI & Privileged & HR & HER2 & Receptor 4-cls & PAM50 & pCR & DRFS & Mean \\
    \midrule
    Radiomics + LR & \good & \bad & 0.617\sig{***} & 0.588\sig{***} & 0.567\sig{***} & \second{0.625}\sig{***} & 0.677\sig{***} & 0.505\sig{*} & 0.596 \\
    Radiomics + MLP & \good & \bad & 0.618\sig{***} & 0.575\sig{***} & 0.589\sig{***} & \second{0.625}\sig{***} & 0.598\sig{***} & 0.513\sig{*} & 0.586 \\
    ResNet-50 (scratch) & \good & \bad & 0.508\sig{***} & 0.493\sig{***} & 0.473\sig{***} & 0.416\sig{***} & 0.486\sig{***} & 0.483\sig{*} & 0.476 \\
    ResNet-50 (ImageNet) & \good & \bad & 0.533\sig{***} & 0.539\sig{***} & 0.483\sig{***} & 0.443\sig{***} & 0.508\sig{***} & 0.498\sig{*} & 0.501 \\
    3DINO CLS + MLP & \good & \bad & 0.589\sig{***} & 0.559\sig{***} & 0.510\sig{***} & 0.490\sig{***} & 0.546\sig{***} & 0.514\sig{*} & 0.535 \\
    MedSAM & \good & \bad & 0.606\sig{***} & 0.625\sig{***} & 0.616\sig{***} & 0.522\sig{***} & 0.558\sig{***} & 0.500\sig{*} & 0.571 \\
    SAM-Med3D & \good & \bad & 0.628\sig{***} & 0.616\sig{***} & 0.583\sig{***} & 0.542\sig{***} & 0.559\sig{***} & 0.492\sig{*} & 0.570 \\
    \midrule
    Vanilla KD & \good & \good & 0.689\sig{**} & 0.699\sig{**} & 0.612\sig{***} & 0.556\sig{***} & 0.659\sig{***} & 0.516\sig{*} & 0.622 \\
    FitNet & \good & \good & 0.668\sig{**} & 0.674\sig{***} & 0.577\sig{***} & 0.554\sig{***} & 0.648\sig{***} & 0.511\sig{*} & 0.605 \\
    SP & \good & \good & 0.682\sig{**} & 0.685\sig{***} & 0.609\sig{***} & 0.551\sig{***} & 0.659\sig{***} & 0.506\sig{*} & 0.615 \\
    RKD & \good & \good & 0.682\sig{**} & 0.679\sig{***} & 0.598\sig{***} & 0.548\sig{***} & 0.694\sig{***} & 0.503\sig{*} & 0.617 \\
    CRD & \good & \good & 0.701\sig{**} & 0.718\sig{**} & \second{0.654}\sig{***} & 0.592\sig{***} & 0.695\sig{***} & 0.521\sig{*} & 0.647 \\
    HKD & \good & \good & 0.696\sig{**} & 0.699\sig{**} & 0.638\sig{***} & 0.585\sig{***} & 0.700\sig{***} & 0.498\sig{*} & 0.636 \\
    CLAT & \good & \good & \second{0.720}\sig{**} & \second{0.749}\sig{**} & \second{0.654}\sig{***} & 0.618\sig{***} & \second{0.715}\sig{**} & \second{0.522}\sig{*} & \second{0.663} \\
    \midrule
    MOST (ours) & \good & \good & \best{0.800} & \best{0.830} & \best{0.813} & \best{0.768} & \best{0.830} & \best{0.719} & \best{0.793} \\
    \bottomrule
  \end{tabular}%
  }
\end{table}

\subsection{Ablation study}
\label{sec:res_ablation}
Table~\ref{tab:ablation} reports the module and component ablations described in Section~\ref{sec:ablation_design}. Every module improved the mean score whichever other modules were present. Averaged over the four settings of the other two modules, SMG added 0.083 to the mean, IB-MoE 0.063 and SRT 0.033. Alone, each module stayed well below MOST: the mean was 0.633 with SRT, 0.667 with IB-MoE and 0.693 with SMG, against 0.793 with all three.

DRFS behaved differently from the classification endpoints. IB-MoE had the largest effect on it, +0.109 on average, and the two other modules helped DRFS only when IB-MoE was present. Without IB-MoE, adding SRT or SMG changed the DRFS C-index by at most 0.006. With IB-MoE, SRT added 0.057 without SMG and 0.126 with it, and SMG added 0.019 without SRT and 0.088 with it. In this ablation, the survival endpoint therefore gained clearly from a more teachable teacher and from gating only when the transfer channel kept the part of the teacher's knowledge that DCE-MRI can reach.

Within IB-MoE, removing any one component lowered every endpoint. The largest drops were in DRFS, up to 0.127 without the bottleneck, and in pCR, up to 0.052; HER2 changed least (0.010 to 0.024). Gradient refinement had the smallest effect on the mean ($-0.013$) and still added 0.031 to the DRFS C-index. Sections~\ref{sec:res_srt}--\ref{sec:res_crg} keep each module in place and examine how it acts.

\begin{table}[tbp]
  \caption{Ablation of MOST. Top: all eight combinations of the three modules (\good{} included, \bad{} removed); the row without any module is vanilla KD. Bottom: one component of IB-MoE removed at a time, with SRT and SMG in place. AUC for the classification endpoints and C-index for DRFS; Mean is the mean over the six endpoints. $\Delta$ is the difference from MOST.}
  \label{tab:ablation}
  \centering
  \small
  \setlength{\tabcolsep}{3.5pt}
  \resizebox{\linewidth}{!}{%
  \begin{tabular}{ccc cccccc c cc}
    \toprule
    SRT & IB-MoE & SMG & HR & HER2 & Receptor 4-cls & PAM50 & pCR & DRFS & $\Delta$DRFS & Mean & $\Delta$Mean \\
    \midrule
    \multicolumn{12}{l}{\textit{Module level: full factorial}} \\
    \bad & \bad & \bad & 0.689 & 0.699 & 0.612 & 0.556 & 0.659 & 0.516 & $-$0.203 & 0.622 & $-$0.171 \\
    \good & \bad & \bad & 0.695 & 0.704 & 0.625 & 0.582 & 0.672 & 0.521 & $-$0.198 & 0.633 & $-$0.160 \\
    \bad & \good & \bad & 0.718 & 0.725 & 0.664 & 0.625 & 0.694 & 0.574 & $-$0.145 & 0.667 & $-$0.126 \\
    \bad & \bad & \good & 0.754 & 0.784 & 0.707 & 0.653 & 0.738 & 0.519 & $-$0.200 & 0.693 & $-$0.100 \\
    \good & \good & \bad & 0.743 & 0.755 & 0.737 & 0.694 & 0.715 & 0.631 & $-$0.088 & 0.713 & $-$0.080 \\
    \good & \bad & \good & 0.754 & 0.823 & 0.765 & 0.691 & 0.803 & 0.525 & $-$0.194 & 0.727 & $-$0.066 \\
    \bad & \good & \good & 0.794 & 0.825 & 0.781 & 0.717 & 0.812 & 0.593 & $-$0.126 & 0.754 & $-$0.039 \\
    \good & \good & \good & \best{0.800} & \best{0.830} & \best{0.813} & \best{0.768} & \best{0.830} & \best{0.719} & ref & \best{0.793} & ref \\
    \midrule
    \multicolumn{12}{l}{\textit{Component level: IB-MoE, with SRT and SMG}} \\
    \multicolumn{3}{l}{Without information bottleneck} & 0.776 & 0.806 & 0.779 & 0.730 & 0.778 & 0.592 & $-$0.127 & 0.744 & $-$0.049 \\
    \multicolumn{3}{l}{Without endpoint gates} & 0.763 & 0.818 & 0.768 & 0.735 & 0.783 & 0.634 & $-$0.085 & 0.750 & $-$0.043 \\
    \multicolumn{3}{l}{Without reachability term ($\beta_2=0$)} & 0.765 & 0.815 & 0.791 & 0.729 & 0.811 & 0.612 & $-$0.107 & 0.754 & $-$0.039 \\
    \multicolumn{3}{l}{Without gradient refinement (PCGrad)} & 0.788 & 0.820 & 0.805 & 0.753 & 0.824 & 0.688 & $-$0.031 & 0.780 & $-$0.013 \\
    \bottomrule
  \end{tabular}}
\end{table}

\subsection{Saliency-Regularized Teacher: modality reliance and student transfer}
\label{sec:res_srt}
Removing SRT from MOST lowered the mean from 0.793 to 0.754 and the DRFS C-index from 0.719 to 0.593 (Table~\ref{tab:ablation}). Table~\ref{tab:srt} asks whether this gain comes from the features that SRT removes or from masking as such. The student is trained in the same way and only the teacher changes. On the development cohort, SRT raised the teacher's mean out-of-fold AUC over the five classification endpoints from 0.862 to 0.881 (Table~\ref{tab:srt}, top). The change differed across endpoints, with rises of 0.076 for pCR and 0.052 for PAM50 against falls of 0.026 for HR and 0.012 for HER2, and the out-of-fold DRFS C-index rose by 0.013. On ACRIN 6698, the only test set with omics, the teacher with SRT was better on every endpoint, by 0.044 to 0.073 in AUC and by 0.100 in DRFS C-index (Table~\ref{tab:srt}, middle). SRT therefore left the teacher's mean accuracy on the development cohort unchanged but improved its generalization to an external cohort, and part of the student's gain, including +0.126 in DRFS, may come from this more robust teacher. The student gains did not simply follow the teacher's accuracy, however. Random masking lowered the teacher's mean out-of-fold AUC to 0.837, below the 0.862 without SRT, yet its student rose from 0.754 to 0.768. Random masking gave about 70\% of the external gain of the teacher (mean 0.815, against 0.773 without masking and 0.834 with SRT) but only about 35\% of the gain of the student (0.768, against 0.754 and 0.793). Random masking of the same fraction $\rho$ thus recovered part of the student's gain (mean 0.768, DRFS 0.641), and masking the most salient features gave the rest. The gain therefore appears to come mainly from removing the features the teacher relies on most, rather than from masking as such or from the teacher's accuracy.

\begin{figure}[tbp]
  \centering
  \includegraphics[width=\linewidth]{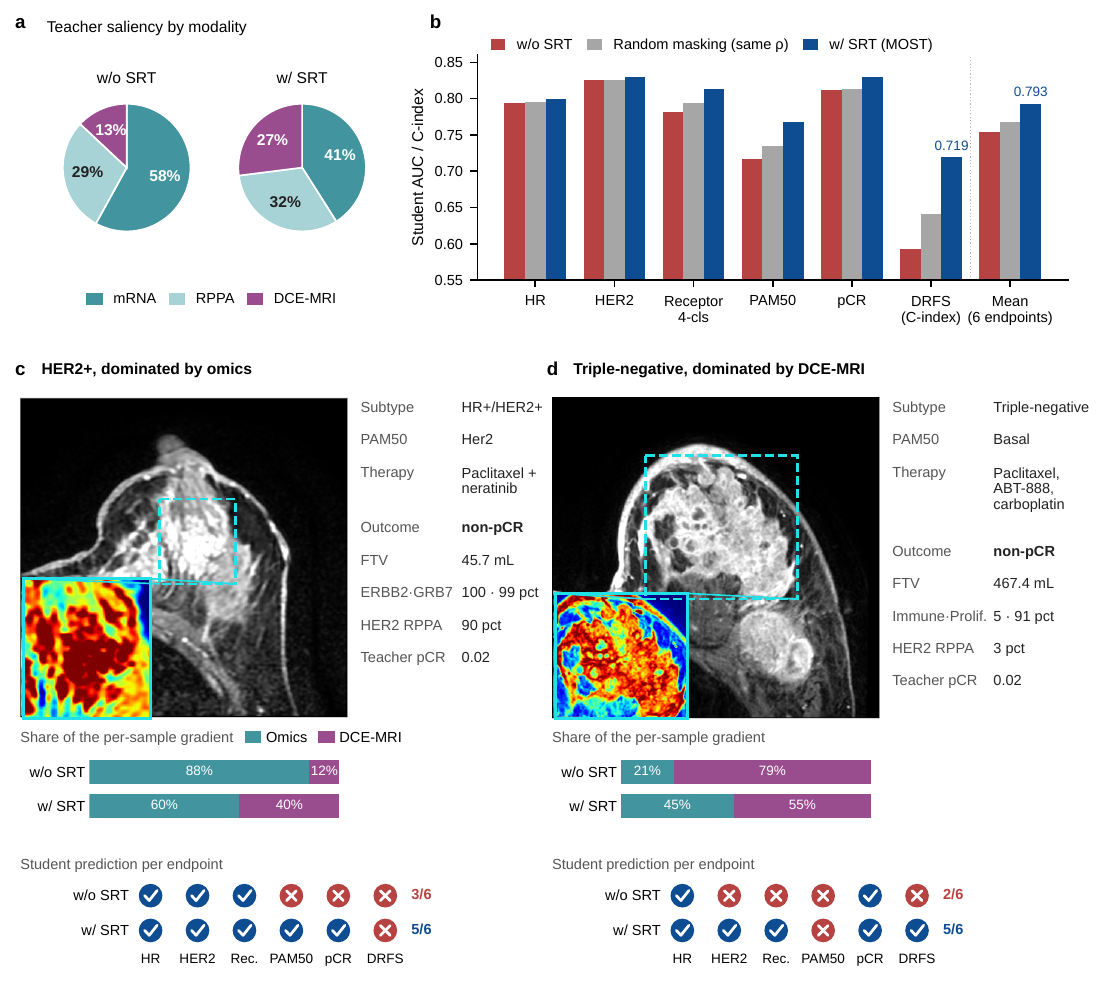}
  \caption{Teacher behaviour and student performance with and without SRT. (a) Share of the teacher's saliency per modality. (b) Student performance for the three teachers of Table~\ref{tab:srt}; AUC for the classification endpoints and C-index for DRFS. (c, d) Two I-SPY2 training patients whose teacher gradient is dominated by one modality: (c) an HR+/HER2+, HER2-enriched tumour dominated by omics, and (d) a triple-negative, basal-like tumour of 467.4\,mL dominated by DCE-MRI. Dashed boxes mark the tumour, and the insets show it enlarged and colour-mapped. Bars give the share of the per-sample loss gradient that reaches the omics and DCE-MRI embeddings, averaged over training epochs. Markers show whether the out-of-fold student prediction for each endpoint was correct (tick) or wrong (cross); DRFS is judged at the landmark $H$.}
  \label{fig:srt}
\end{figure}

Fig.~\ref{fig:srt} shows what SRT changes. Without SRT, the reliance of Eq.~\eqref{eq:reliance} was 58\% on mRNA and 13\% on DCE-MRI. With SRT, the shares were 41\% and 27\% (Fig.~\ref{fig:srt}a). The student improved on every endpoint, most for DRFS, and random masking moved it only part of the way (Fig.~\ref{fig:srt}b). As a test-time probe, we also replaced the teacher's top-$\rho$ salient features with the cohort mean. The teacher without SRT fell from an AUC of 0.862 to 0.702, whereas the teacher with SRT held 0.821. Two training patients show the same shift (Fig.~\ref{fig:srt}c,d). For an HR+/HER2+ tumour with \textit{ERBB2} and \textit{GRB7} at the 100th and 99th cohort percentiles, the omics share of the gradient fell from 88\% to 60\%. For a triple-negative tumour of 467\,mL, which the teacher fitted mainly from DCE-MRI, the DCE-MRI share fell from 79\% to 55\%. In these two patients, SRT therefore balanced the teacher's gradient across modalities in both directions. For the same patients, the out-of-fold student (one of $K$ fold students, each trained in the same way on the other folds) was correct on 3 and 2 of the six endpoints when trained from the teacher without SRT, and on 5 of 6 for each with SRT. At equal development-cohort accuracy, the teacher that relied more on DCE-MRI produced the better student, in line with the modality focusing hypothesis~\citep{xue2023modality}.

The teacher's saliency was also less concentrated with SRT. The top 5\% of embedding features carried 59\% of it without SRT and 29\% with SRT, so the predictions of the SRT teacher depended less on a small group of features.

\begin{table}[tbp]
  \caption{Effect of the Saliency-Regularized Teacher. Only the way the teacher is trained changes; the student is trained in the same way. Top: the teacher's own performance with all inputs, out of fold on I-SPY2. Middle: the teacher on ACRIN 6698, the only test set with omics. Bottom: the student on the test sets. Random masking masks a random fraction $\rho$ of features during teacher training instead of the most salient ones. AUC for the classification endpoints and C-index for DRFS; Mean is the mean over the six endpoints. On I-SPY2, the teacher's mean AUC over the five classification endpoints was 0.862 without SRT, 0.837 with random masking and 0.881 with SRT. Teacher values on ACRIN 6698 come from the teacher trained on I-SPY2.}
  \label{tab:srt}
  \centering
  \small
  \setlength{\tabcolsep}{4pt}
  \begin{tabular}{l ccccc c c}
    \toprule
    Teacher training & HR & HER2 & Receptor 4-cls & PAM50 & pCR & DRFS & Mean \\
    \midrule
    \multicolumn{8}{l}{\textit{Teacher, out of fold on I-SPY2 (DCE-MRI and omics)}} \\
    Without SRT & 0.919 & 0.914 & 0.878 & 0.835 & 0.762 & 0.723 & 0.839 \\
    Random masking, same $\rho$ & 0.877 & 0.907 & 0.854 & 0.808 & 0.739 & 0.719 & 0.817 \\
    With SRT (MOST) & 0.893 & 0.902 & 0.883 & 0.887 & 0.838 & 0.736 & 0.857 \\
    Change (with vs without) & $-0.026$ & $-0.012$ & +0.005 & +0.052 & +0.076 & +0.013 & +0.018 \\
    \midrule
    \multicolumn{8}{l}{\textit{Teacher, ACRIN 6698 (DCE-MRI and omics)}} \\
    Without SRT & 0.790 & 0.833 & 0.812 & 0.812 & 0.758 & 0.633 & 0.773 \\
    Random masking, same $\rho$ & 0.843 & 0.862 & 0.858 & 0.821 & 0.794 & 0.712 & 0.815 \\
    With SRT (MOST) & 0.863 & 0.887 & 0.876 & 0.833 & 0.813 & 0.733 & 0.834 \\
    Change (with vs without) & +0.073 & +0.054 & +0.064 & +0.021 & +0.055 & +0.100 & +0.061 \\
    \midrule
    \multicolumn{8}{l}{\textit{Student, test sets (DCE-MRI only)}} \\
    Without SRT & 0.794 & 0.825 & 0.781 & 0.717 & 0.812 & 0.593 & 0.754 \\
    Random masking, same $\rho$ & 0.796 & 0.826 & 0.794 & 0.735 & 0.813 & 0.641 & 0.768 \\
    With SRT (MOST) & \best{0.800} & \best{0.830} & \best{0.813} & \best{0.768} & \best{0.830} & \best{0.719} & \best{0.793} \\
    Change (with vs without) & +0.006 & +0.005 & +0.032 & +0.051 & +0.018 & +0.126 & +0.039 \\
    \bottomrule
  \end{tabular}
\end{table}

\subsection{IB-MoE: reachability, expert routing and gradient refinement}
\label{sec:res_ibmoe}
Removing IB-MoE lowered the DRFS C-index of MOST from 0.719 to 0.525, the largest drop of any module, and each of its components contributed (Table~\ref{tab:ablation}). Table~\ref{tab:beta} varies the weight of the reachability term with the rest of MOST fixed. Performance rose from $\beta_2=0$ to $\beta_2=0.1$ on every endpoint and fell beyond it, most for PAM50 (0.714 at $\beta_2=1$) and DRFS (0.678).

\begin{figure}[tbp]
  \centering
  \includegraphics[width=\linewidth]{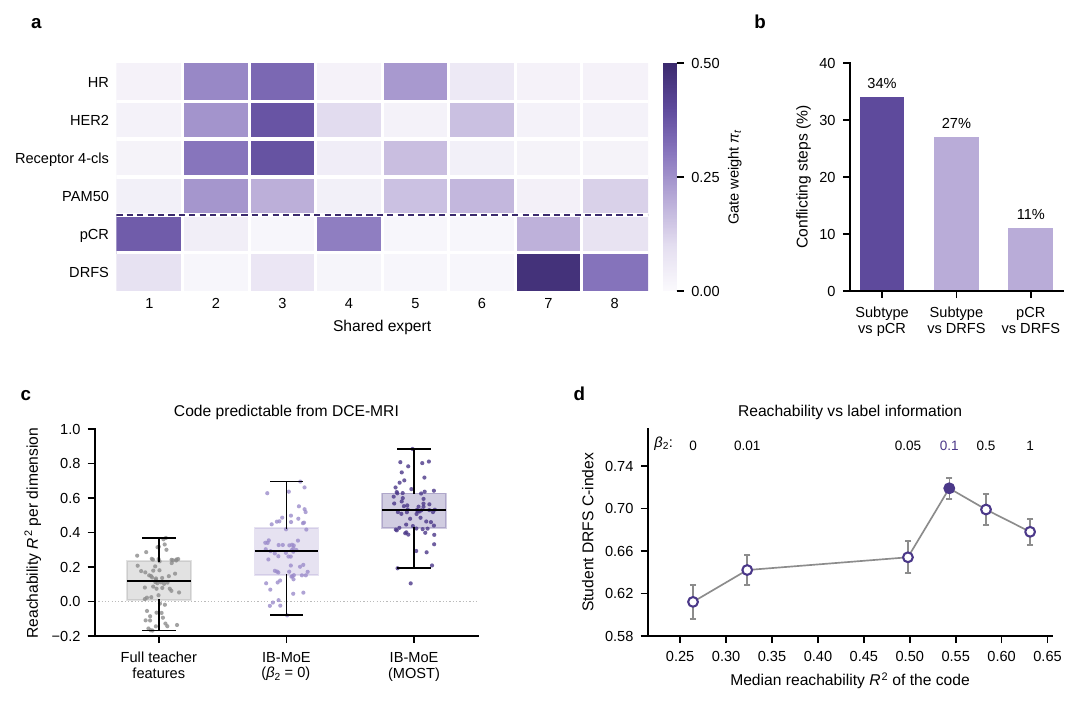}
  \caption{IB-MoE in the student. (a) Average gate weight $\pi_t$ of each endpoint over the eight shared experts; the dashed line separates the four subtype endpoints from pCR and DRFS. (b) Share of training steps in which the gradients of two endpoints on the shared parameters had a negative inner product, with the pairs of the six endpoints grouped by clinical family. (c) Reachability $R^2$ of each dimension of the transmitted code, estimated by out-of-fold ridge regression from the student's DCE-MRI features, for full teacher features, the bottleneck without the reachability term ($\beta_2=0$) and MOST; out-of-fold $R^2$ is negative when a dimension is predicted less well than by its mean. (d) Median reachability of the code and student DRFS C-index across $\beta_2$; error bars show the bootstrap standard error, and the filled marker is the setting used in MOST.}
  \label{fig:experts}
\end{figure}

Fig.~\ref{fig:experts}c,d tests whether the bottleneck transmits what DCE-MRI can reach. We regressed each dimension of the transmitted code on the student's DCE-MRI features with out-of-fold ridge regression and took the $R^2$ as its reachability. The median reachability was 0.118 for the full teacher features, 0.289 for the bottleneck without the reachability term and 0.528 for MOST (Fig.~\ref{fig:experts}c). These per-dimension values come from a single final checkpoint, whereas Table~\ref{tab:beta} and Fig.~\ref{fig:experts}d report means over three seeds, so the medians differ slightly (0.528 against 0.543 for MOST, and 0.289 against 0.264 for $\beta_2=0$). Across the $\beta_2$ sweep of Table~\ref{tab:beta}, the median reachability rose from 0.264 to 0.631, and the DRFS C-index peaked at 0.719 for $\beta_2=$ 0.1 (Fig.~\ref{fig:experts}d). The rise was not proportional to reachability. From $\beta_2=0.01$ to 0.05, the median reachability rose by 0.175 and the DRFS C-index by 0.012; from 0.05 to 0.1, reachability rose by only 0.045 and the C-index by 0.065, more than three times the bootstrap standard error of either point. The survival endpoint therefore appears to gain once the code passes a threshold of reachability near $\beta_2=0.1$, rather than in proportion to it. At larger $\beta_2$ the C-index fell, to 0.678 at $\beta_2=1$, which suggests that the code gave up label information. These results suggest that the student gains from the part of the teacher's knowledge that it can reach, and that the reachability term trades this part against the label information the code keeps.

The gates learned a different route for each group of endpoints (Fig.~\ref{fig:experts}a). Subtype endpoints shared experts 2 and 3, whereas pCR and DRFS drew mainly on experts 1, 4, 7 and 8. Endpoint gradients on the shared parameters conflicted often: subtype and pCR in 34\% of training steps, subtype and DRFS in 27\%, and pCR and DRFS in 11\% (Fig.~\ref{fig:experts}b). Removing only the conflicting component added 0.031 to the DRFS C-index (Table~\ref{tab:ablation}).

\begin{table}[tbp]
  \caption{Weight $\beta_2$ of the reachability term, with the rest of MOST fixed. Reachability is the median, over the dimensions of the transmitted code, of the out-of-fold $R^2$ from the student's DCE-MRI features (mean over three seeds; Fig.~\ref{fig:experts}d). AUC for the classification endpoints and C-index for DRFS; Mean is the mean over the six endpoints.}
  \label{tab:beta}
  \centering
  \small
  \setlength{\tabcolsep}{4pt}
  \begin{tabular}{lc ccccc c c}
    \toprule
    $\beta_2$ & Reachability & HR & HER2 & Receptor 4-cls & PAM50 & pCR & DRFS & Mean \\
    \midrule
    0 & 0.264 & 0.765 & 0.815 & 0.791 & 0.729 & 0.811 & 0.612 & 0.754 \\
    0.01 & 0.323 & 0.788 & 0.820 & 0.806 & 0.748 & 0.814 & 0.642 & 0.770 \\
    0.05 & 0.498 & 0.793 & 0.824 & 0.808 & 0.760 & 0.823 & 0.654 & 0.777 \\
    0.1 (MOST) & 0.543 & \best{0.800} & \best{0.830} & \best{0.813} & \best{0.768} & \best{0.830} & \best{0.719} & \best{0.793} \\
    0.5 & 0.583 & 0.796 & 0.822 & 0.803 & 0.755 & 0.816 & 0.699 & 0.782 \\
    1 & 0.631 & 0.789 & 0.818 & 0.789 & 0.714 & 0.811 & 0.678 & 0.767 \\
    \bottomrule
  \end{tabular}
\end{table}

\subsection{Semiparametric Margin-Calibrated Gating against in-sample teacher errors}
\label{sec:res_crg}
\begin{figure}[tbp]
  \centering
  \includegraphics[width=\linewidth]{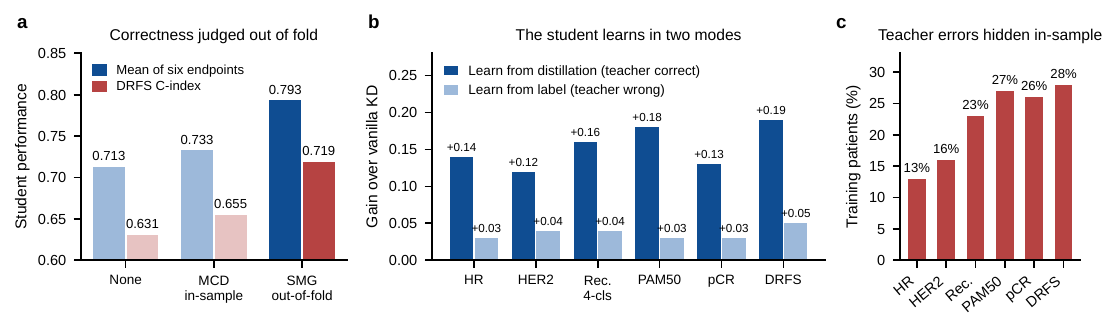}
  \caption{SMG in the student. (a) Student performance when the gate judges teacher correctness not at all, in-sample as in MCD~\citep{mishra2026correctness}, or out of fold (SMG). (b) Gain of MOST over vanilla KD in the patients whose held-out teacher was correct, which receive distillation, and in those whose held-out teacher was incorrect, which learn from the label alone. AUC for the classification endpoints and C-index for DRFS. (c) Share of training patients that the teacher classifies correctly once it has seen them but incorrectly when it has not; the in-sample gate of MCD keeps guiding them, and SMG withholds the guidance.}
  \label{fig:crg}
\end{figure}

SMG had the largest effect of the three modules on the mean (Table~\ref{tab:ablation}). Removing it from MOST lowered every endpoint, and the mean from 0.793 to 0.713. Table~\ref{tab:crg} keeps the gate and changes how it judges the teacher. The source of the judgement mattered most (Fig.~\ref{fig:crg}a). Gating by in-sample correctness, as in MCD~\citep{mishra2026correctness}, raised the mean to 0.733, and gating by out-of-fold correctness raised it to 0.793. DRFS followed the same order (0.631, 0.655 and 0.719). The weight floor mattered less: the mean stayed between 0.786 and 0.793 for $w_{\min}$ from 0 to 0.5, and between 0.781 and 0.793 for $K$ from 3 to 10. Most of the gain therefore appears to come from where the gate opens.

MOST improved over vanilla KD in both groups of patients that SMG separates (Fig.~\ref{fig:crg}b). Where the held-out teacher was correct and its guidance was used, the gain ranged from +0.12 (HER2) to +0.19 (DRFS). Where it was incorrect and the student learned from the label alone, the gain was smaller, from +0.03 to +0.05, and stayed positive on every endpoint. Withholding guidance from these patients therefore did not lower performance in this group relative to vanilla KD, and the gain was concentrated where the teacher was correct.

Fig.~\ref{fig:crg}c counts the guidance that SMG withholds. Between 13\% (HR) and 28\% (DRFS) of training patients were classified correctly by the teacher that had seen them but incorrectly by the teacher that had not. The in-sample gate of MCD~\citep{mishra2026correctness} keeps guiding all of these patients, whereas SMG trains them on the label. They were most frequent for PAM50, pCR and DRFS.

\begin{table}[tbp]
  \caption{Design choices of Semiparametric Margin-Calibrated Gating, with the rest of MOST fixed. The judgement source decides whose correctness opens the gate; $w_{\min}$ is the lowest weight given when the held-out teacher is correct, reached when the student's margin is at least the teacher's; $K$ is the number of cross-fitting folds. AUC for the classification endpoints and C-index for DRFS; Mean is the mean over the six endpoints.}
  \label{tab:crg}
  \centering
  \small
  \setlength{\tabcolsep}{4pt}
  \begin{tabular}{l ccccc c c}
    \toprule
    Setting & HR & HER2 & Receptor 4-cls & PAM50 & pCR & DRFS & Mean \\
    \midrule
    \multicolumn{8}{l}{\textit{Judgement source} ($w_{\min}=0.25$, $K=5$)} \\
    None ($w_K=1$) & 0.743 & 0.755 & 0.737 & 0.694 & 0.715 & 0.631 & 0.713 \\
    In-sample (MCD) & 0.751 & 0.773 & 0.765 & 0.717 & 0.734 & 0.655 & 0.733 \\
    Out-of-fold (SMG, MOST) & \best{0.800} & \best{0.830} & \best{0.813} & \best{0.768} & \best{0.830} & \best{0.719} & \best{0.793} \\
    \midrule
    \multicolumn{8}{l}{\textit{Weight floor} $w_{\min}$ ($K=5$)} \\
    0 & 0.796 & 0.825 & 0.806 & 0.753 & 0.823 & 0.712 & 0.786 \\
    0.25 (MOST) & \best{0.800} & \best{0.830} & \best{0.813} & \best{0.768} & \best{0.830} & \best{0.719} & \best{0.793} \\
    0.5 & 0.799 & 0.828 & 0.810 & 0.758 & 0.826 & 0.714 & 0.789 \\
    \midrule
    \multicolumn{8}{l}{\textit{Number of folds} $K$ ($w_{\min}=0.25$)} \\
    3 & 0.795 & 0.824 & 0.793 & 0.750 & 0.816 & 0.708 & 0.781 \\
    5 (MOST) & 0.800 & \best{0.830} & \best{0.813} & \best{0.768} & \best{0.830} & \best{0.719} & \best{0.793} \\
    10 & \best{0.803} & 0.822 & 0.811 & 0.760 & 0.825 & 0.713 & 0.789 \\
    \bottomrule
  \end{tabular}
\end{table}

\subsection{Sources of the gain: architecture, self-distillation and paired omics}
\label{sec:res_sources}
Table~\ref{tab:sources} separates the gain of MOST over DCE-MRI-only models into the contributions of the student architecture, self-distillation and the paired omics (Section~\ref{sec:ablation_design}). All controls were below MOST on the five classification endpoints (bootstrap $p<0.05$).

\emph{Architecture and multitask learning.} Without a teacher, the frozen 3DINO encoder with the trainable adapter raised the mean from 0.535, for the CLS token with an MLP, to 0.590. The endpoint gates, shared experts and gradient refinement of the MOST student added 0.015 (0.605). Fine-tuning 3DINO with LoRA added only 0.002 over the frozen encoder (0.607). On 717 training patients, the best label-only student therefore reached about 0.61, 0.186 below MOST, and below vanilla KD with the omics teacher (0.622; Table~\ref{tab:ablation}).

\emph{Self-distillation.} With the LoRA-tuned DCE-MRI-only model as teacher, cross-fitted vanilla KD added 0.009 to the frozen-backbone multitask label-only student (0.605), and the full MOST pipeline added 0.037 (0.642). SRT, IB-MoE and SMG therefore help without omics, but they closed only a fifth of the gap between the label-only student and MOST, and the DRFS C-index stayed at 0.569.

\emph{Paired omics.} With the same pipeline, replacing the DCE-MRI-only teacher by the paired omics teacher raised the mean from 0.642 to 0.793. Randomly permuted omics gave 0.624, below the DCE-MRI-only teacher, which suggests that omics that did not belong to the patient acted as noise. Permuting within patient label strata gave a teacher with a mean AUC of 0.721, against 0.881 for the real one, and its student reached 0.694. Of the gain of 0.151 that the paired omics brought over the DCE-MRI-only teacher, 0.052 survived the stratified permutation and 0.099 required the omics of the same patient. Among the endpoints whose labels the strata preserved, the patient-specific part mattered more for pCR (0.103) and the receptor four-class subtype (0.095) than for HER2 (0.077) and HR (0.083). The drop was largest for DRFS (0.132) and PAM50 (0.107), whose labels the strata did not preserve, so these two drops include label-level information as well. The code of the stratified-permutation teacher was also less predictable from DCE-MRI, with a median reachability of 0.276 against 0.528 for MOST.

\begin{table}[tbp]
  \caption{Sources of the gain. All students share the DCE-MRI-only architecture and test sets of MOST, except the CLS baseline of Table~\ref{tab:main}. Teacher AUC is the teacher's mean out-of-fold AUC over the five classification endpoints on I-SPY2. LoRA, low-rank adaptation of 3DINO on DCE-MRI. Omics from other patients: within each fold, omics profiles were permuted across patients, at random or within patient label strata (the same receptor four-class subtype and pCR status), and the full MOST pipeline was trained on the permuted pairs. AUC for the classification endpoints and C-index for DRFS; Mean is the mean over the six endpoints.}
  \label{tab:sources}
  \centering
  \small
  \setlength{\tabcolsep}{4pt}
  \resizebox{\linewidth}{!}{%
  \begin{tabular}{l c ccccc c c}
    \toprule
    Setting & Teacher AUC & HR & HER2 & Receptor 4-cls & PAM50 & pCR & DRFS & Mean \\
    \midrule
    \multicolumn{9}{l}{\textit{No teacher (labels only)}} \\
    3DINO CLS + MLP (Table~\ref{tab:main}) & -- & 0.589 & 0.559 & 0.510 & 0.490 & 0.546 & 0.514 & 0.535 \\
    Frozen 3DINO + adapter, single-task & -- & 0.635 & 0.625 & 0.587 & 0.528 & 0.635 & 0.531 & 0.590 \\
    Frozen 3DINO + adapter, multitask & -- & 0.663 & 0.656 & 0.597 & 0.550 & 0.637 & 0.525 & 0.605 \\
    3DINO + LoRA, multitask & -- & 0.649 & 0.668 & 0.563 & 0.557 & 0.645 & 0.559 & 0.607 \\
    \midrule
    \multicolumn{9}{l}{\textit{DCE-MRI-only teacher (self-distillation)}} \\
    Cross-fitted vanilla KD & 0.646 & 0.660 & 0.684 & 0.585 & 0.583 & 0.628 & 0.544 & 0.614 \\
    Full MOST pipeline & 0.643 & 0.716 & 0.697 & 0.642 & 0.576 & 0.650 & 0.569 & 0.642 \\
    \midrule
    \multicolumn{9}{l}{\textit{Omics from other patients}} \\
    Random permutation & 0.601 & 0.695 & 0.677 & 0.622 & 0.567 & 0.636 & 0.547 & 0.624 \\
    Permutation within patient label strata & 0.721 & 0.717 & 0.753 & 0.718 & 0.661 & 0.727 & 0.587 & 0.694 \\
    \midrule
    \multicolumn{9}{l}{\textit{Omics teacher, true pairing}} \\
    MOST & 0.881 & \best{0.800} & \best{0.830} & \best{0.813} & \best{0.768} & \best{0.830} & \best{0.719} & \best{0.793} \\
    \bottomrule
  \end{tabular}}
\end{table}

\subsection{Case studies in individual patients}
\label{sec:res_cases}
\begin{figure}[tbp]
  \centering
  \includegraphics[width=\linewidth]{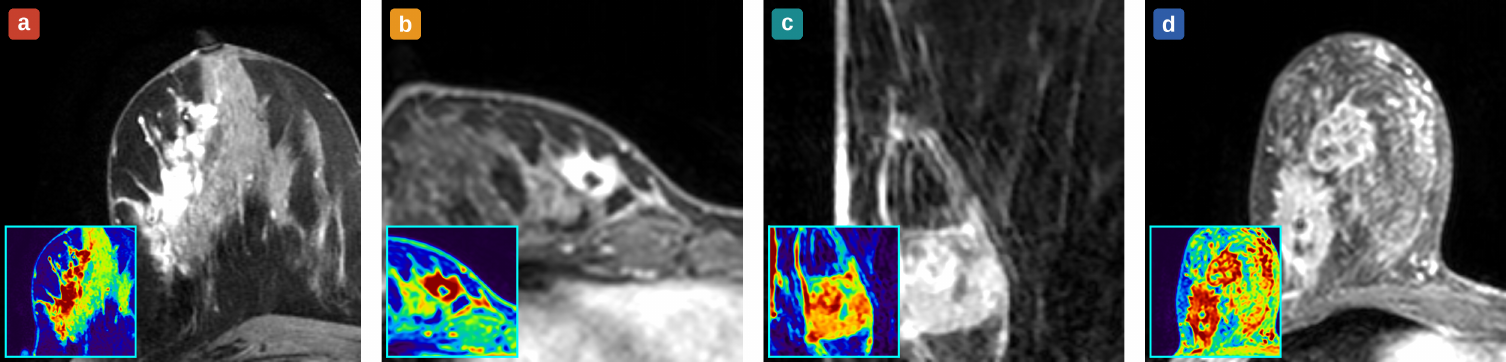}
  \caption{Baseline DCE-MRI of four test samples from ACRIN 6698 (early post-contrast phase, largest tumour slice; insets show colour-mapped enhancement). (a)--(d) Cases 1 to 4, illustrating what (a), how (b) and whether (c, d) to transfer; warm tags mark (a, b) and cool tags mark (c, d). Details of each case are given in the matching column of Table~\ref{tab:cases}.}
  \label{fig:cases}

  \vspace{8pt}
  \captionof{table}{Details of the four cases. Each column carries the colour tag of its panel in Fig.~\ref{fig:cases}: warm tags for Cases 1 and 2 (what and how to transfer), cool tags for Cases 3 and 4 (whether to transfer). Probabilities use a 0.5 threshold; percentiles are within the cohort. Teacher values come from the teacher trained on I-SPY2, which had not seen these patients, and student values from the deployed students. The margins of Cases 3 and 4 are computed post hoc for illustration; no gate is applied at test time.}
  \label{tab:cases}
  \centering
  \small
  \resizebox{\linewidth}{!}{%
  \begin{tabular}{lllll}
    \toprule
     & \casetag{caseA}{a} \textcolor{caseA}{\textbf{Case 1}}: one marker decides & \casetag{caseB}{b} \textcolor{caseB}{\textbf{Case 2}}: endpoints disagree & \casetag{caseC}{c} \textcolor{caseC}{\textbf{Case 3}}: teacher wrong (pCR) & \casetag{caseD}{d} \textcolor{caseD}{\textbf{Case 4}}: teacher wrong (HER2) \\
    \midrule
    Outcome & non-pCR & pCR & pCR & non-pCR \\
    Subtype, PAM50 & HR+/HER2+, HER2-enriched & HR+/HER2$-$, luminal A & HR+/HER2$-$, basal-like & TN, luminal A \\
    Key signal & \makecell[l]{\textit{ERBB2}, \textit{GRB7}, RPPA:\\90, 100, 100 pct} & \makecell[l]{ER, immune axis:\\97, 81 pct} & \makecell[l]{Proliferation 96 pct,\\ER-low} & \makecell[l]{HER2-low,\\stroma-rich} \\
    Teacher & HER2+ 0.93 (full) & n/a (routing case) & pCR 0.43 & HER2+ 0.97; pCR 0.20 \\
    Mechanism & \makecell[l]{Masked HER2+:\\0.41 (w/o SRT), 0.79 (w/ SRT)} & \makecell[l]{Top expert HR: E2, pCR: E4;\\pCR 0.34 (shared), 0.90 (MOST)} & \makecell[l]{$m_T=-0.27$ (post hoc);\\pCR: 0.312 (w/o SMG), 0.683 (MOST)} & \makecell[l]{$m_T(\mathrm{HER2})=-3.58$ (post hoc);\\HER2+: 0.653 (w/o SMG), 0.182 (MOST)} \\
    \bottomrule
  \end{tabular}%
  }
\end{figure}

Fig.~\ref{fig:cases} and Table~\ref{tab:cases} follow the three questions in four test patients from ACRIN 6698. \emph{What to transfer} (Case 1, Fig.~\ref{fig:cases}a). The tumour was HR+/HER2+, with \textit{ERBB2}, \textit{GRB7} and HER2 protein near the top of the cohort range, a profile similar to that of the I-SPY2 training patient in Fig.~\ref{fig:srt}c. With its top markers masked, the teacher without SRT dropped its HER2-positive probability from 0.93 to 0.41, whereas the SRT teacher kept 0.79. Its prediction for this patient therefore did not rest on the amplification alone. \emph{How to transfer} (Case 2, Fig.~\ref{fig:cases}b). A luminal A tumour reached pCR, an uncommon response for this subtype. The HR and pCR gates selected different top experts (E2 and E4), and MOST predicted pCR with a probability of 0.90, against 0.34 for a single shared head. Endpoint-specific routes let the response prediction depart from the subtype. \emph{Whether to transfer} (Cases 3 and 4, Fig.~\ref{fig:cases}c,d). These test patients were not used in training, so SMG did not act on them. Because ACRIN 6698 also carries omics, we scored them with the teacher trained on I-SPY2, which had not seen them, and compared the deployed students trained with and without SMG. In Case 3, the teacher under-called pCR (0.43, margin $-0.27$), a margin at which SMG withholds guidance from a training patient. The student trained without SMG followed the teacher (pCR 0.312), whereas the MOST student predicted 0.683. In Case 4, the teacher called a triple-negative, HER2-low tumour HER2-positive with a probability of 0.97 (margin $-3.58$). The student trained without SMG also called it HER2-positive (0.653), whereas the MOST student did not (0.182). In both cases, the student that had not imitated the teacher on unreliable training patients did not reproduce its error.

\FloatBarrier

\section{Discussion}
\label{sec:discussion}

\subsection{What makes a teacher teachable}
MOST organizes privileged distillation around two principles: learning broadly across modalities, with multimodal optimization regularized to suppress dominant-feature shortcuts, and teaching selectively across endpoints and patients. It raised the mean score of a DCE-MRI-only model over the six endpoints from 0.663, for the state-of-the-art CLAT, to 0.793. Read together, the ablations suggest that teachability depends on two coupled conditions beyond teacher accuracy: how broadly the teacher forms its decision across evidence the student can observe, and how selectively its knowledge is filtered for DCE-MRI reachability, routed per endpoint and gated by held-out reliability. The factorial ablation also indicated that broad learning and selective teaching do not act independently. SRT and SMG improved DRFS by more than 0.006 only when IB-MoE kept the reachable part of the teacher's knowledge, which suggested that the transfer channel bounds what a more broadly trained teacher and a better-placed gate can deliver for survival.

The SRT experiment indicated that accuracy and teachability can come apart. On the development cohort, SRT raised the teacher's mean out-of-fold AUC by 0.019 (0.881 against 0.862) but the student's DRFS C-index by 0.126, and random masking lowered the teacher's accuracy (0.837) yet raised the student's mean (0.768 against 0.754). The teacher with SRT also generalized better to ACRIN 6698 (mean 0.834 against 0.773), so this experiment alone does not separate teachability from the robustness of the teacher. Random masking, which gave most of the teacher's external gain but only about a third of the student's, and the permutation controls of Section~\ref{sec:res_sources} indicated that teachability contributes beyond robustness. The masking test suggested why. When its most salient features were hidden, the teacher trained without SRT fell to an AUC of 0.702, whereas the SRT teacher held 0.821, so its knowledge rested on a wider set of evidence. Random masking at the same rate recovered only part of the gain (mean 0.768, against 0.754 without SRT and 0.793 with it), which indicated that the features removed, and not the amount of masking alone, drove most of the effect. Saliency concentration gave a direct measure of this breadth. The top 5\% of features carried 59\% of the teacher's saliency without SRT and 29\% with it. A teacher whose evidence is spread in this way offers the student several routes to the same decision, and some of these routes pass through DCE-MRI. Teacher accuracy is the quantity most privileged-distillation studies report about their teachers. In our experiments, the evidence a teacher relied on tracked what the student gained, whereas its accuracy on the development cohort did not consistently do so. This observation suggests an extension of the modality focusing hypothesis~\citep{xue2023modality} from a property of a fixed teacher to a property that can be trained into it.

The IB-MoE ablation suggested that the student gains less from more knowledge than from knowledge it can reach. Imitating the full teacher features gave a DRFS C-index of 0.525, lower than removing any single component. Removing the bottleneck cost the most (0.592), followed by the reachability term (0.612) and the endpoint gates (0.634). This order indicated that filtering what is transmitted matters more for survival than how it is routed. The reachability analysis supported this reading. The bottleneck raised the median reachability of the transmitted code from 0.118 for the full teacher features to 0.528. The $\beta_2$ sweep suggested that reachability and label information compete: the DRFS C-index rose with reachability up to $\beta_2=$ 0.1 and fell when the code kept too little about the label. What the student can learn therefore appears to be limited by both what the teacher knows and what the deployed modality can carry. The learned routes pointed the same way. Subtype endpoints shared experts 2 and 3, whereas pCR and DRFS drew mainly on experts 1, 4, 7 and 8, which suggested that response and recurrence draw on DCE-MRI information beyond what defines the subtype. Case 2 showed the consequence for one patient: a luminal A tumour that reached pCR was predicted at 0.90 by the routed student and at 0.34 by a single shared head.

The SMG experiment indicated that where reliability is measured matters as much as how it is used. The same fold teachers, gated by two correctness judgements, gave mean scores of 0.733 and 0.793, and the only difference was whether the teacher had seen the patient it was judged on. In-sample correctness describes how well a teacher fits its training data, which makes it poorly suited to locating the patients on which the teacher would fail. The hidden-error analysis quantified this gap. Between 13\% and 28\% of training patients were classified correctly in-sample but wrongly out of fold. Errors of this kind are unlikely to be detected by scores computed on the training fit, and they were most frequent for PAM50, pCR and DRFS. Cross-fitting~\citep{dao2021knowledge} turns this question into an out-of-sample one. Performance varied only between 0.786 and 0.793 across $w_{\min}$ from 0 to 0.5, which indicated that the gain came from deciding where to open the gate and not from how strongly the guidance was weighted. On patients the held-out teacher got wrong, the student still gained from 0.03 to 0.05 over vanilla KD, consistent with label supervision taking the place of misleading guidance. The same reasoning applies to confidence- and uncertainty-based schemes~\citep{wei2023mmanet,zhao2025evidence,hou2026biokd}, whose scores are also computed on patients the teacher was trained on.

Taken together with the control experiments in Section~\ref{sec:res_sources}, these findings suggest that teachability is a joint property of how a teacher learns and how it transfers knowledge to a given modality, endpoint and patient, and that teacher accuracy alone does not determine what the student gains. In our experiments, a multimodal teacher was most useful to a DCE-MRI student when it learned broadly enough to draw on evidence visible in imaging, and taught selectively by transmitting only DCE-MRI-reachable, endpoint-specific knowledge where a held-out teacher was reliable.

\subsection{What the paired omics contribute}
The control experiments addressed two concerns that the module ablation leaves open: whether the gain of MOST comes from its student architecture and training machinery rather than from the omics, and whether a teacher whose code is constrained to be predictable from DCE-MRI still has anything to teach that DCE-MRI alone cannot. The decomposition in Table~\ref{tab:sources} suggested that the architecture and multitask learning brought the label-only student to about 0.61, that self-distillation with the full pipeline added 0.037, and that the paired omics added 0.151, of which 0.099 required the omics of the same patient. The student architecture and the pipeline mattered, but most of the gain over DCE-MRI-only models came from the paired omics, and about two thirds of that gain required the omics of the same patient.

This result also bears on the apparent tension in IB-MoE. Its reachability term keeps the part of the teacher code that DCE-MRI can predict, which might suggest that the omics add nothing an imaging model could not find on its own. The controls indicated that reachable is not the same as learnable from labels. A DCE-MRI-only teacher, whose knowledge is reachable by construction, raised the student to 0.642; the omics teacher, filtered to its reachable part, raised it to 0.793. With 717 training patients, the labels alone did not point the student to the imaging patterns that the omics identified. This reading is in line with the view of privileged information as a guide that lowers the difficulty of the learning problem rather than as a source of features the student must reproduce~\citep{vapnik2015learning,lopezpaz2016unifying}: the omics indicate which DCE-MRI patterns matter for each patient, and the bottleneck keeps only the patterns the image contains.

The permutation controls separated label-level from patient-specific information. A teacher trained on omics permuted within patient label strata, which still encoded each patient's receptor subtype and pCR, reached a mean AUC of 0.721 against 0.881 for the real teacher. Its student reached 0.694 against 0.793, and its code was less predictable from DCE-MRI (median reachability 0.276 against 0.528). Its knowledge was consistent with the labels but not anchored in the patient's image. Random permutation lowered the student below the DCE-MRI-only teacher (0.624 against 0.642), which suggested that omics unrelated to the patient whose image the student sees add noise rather than guidance.

\subsection{Relation to multimodal balancing and knowledge decomposition}
Balancing methods such as OGM-GE, PMR and the greedy-learner remedy improve multimodal models that keep all inputs at test time~\citep{peng2022balanced,fan2023pmr,wu2022characterizing}. SRT brings the same concern into privileged distillation, where the under-used modality is the deployed one, and evaluates balance by what the student gains. Decomposition methods such as GMKDN and DANTE separate shared from modality-specific knowledge after the teacher has formed it~\citep{zhang2026online,zhang2026disentangling}. SRT acts while the teacher learns, and IB-MoE adds endpoint-specific routes to the shared part. TriDeNT preserves what only the primary modality carries~\citep{farndale2025trident}. In MOST the label term in Eq.~\eqref{eq:objective} plays this role, so the student keeps DCE-MRI-specific signal alongside the knowledge it receives from the omics.

\subsection{Limitations and future work}
PAM50 and DRFS labels were available only in ACRIN 6698 among the test sets ($n=262$ for PAM50; 59 patients with DRFS follow-up and 13 events), so these two endpoints were validated in a single cohort. The paired training cohort, I-SPY2, contained 717 patients from one trial, and each fold teacher saw $(K-1)/K$ of them. The other four endpoints were tested across two public trials and four in-house cohorts from three hospitals in China ($n=1{,}303$ in total). SRT widened the teacher's evidence and raised its reliance on DCE-MRI together; an intervention restricted to omics features would separate the two effects. The stratified permutation preserved only the receptor subtype and pCR, and only at the resolution of its strata. Part of the 0.052 it retained may still be patient-specific, whereas the 0.099 attributed to patient-specific omics also contains label-level information on PAM50 and DRFS, so this split is approximate. The self-distillation control used a single LoRA configuration of the same backbone. Reachability was estimated with a linear regressor, so it gives a lower bound on what a non-linear student can extract from DCE-MRI. Low saliency on DCE-MRI measures the teacher's reliance on the image, and a linear probe of its image branch against an MRI-only encoder would measure how well that branch has learned.

Four extensions follow directly. External cohorts with paired omics and follow-up will extend PAM50 and DRFS validation. Early-treatment DCE-MRI can add response monitoring during NACT. The learned experts can be linked to molecular pathways through gene-set enrichment analysis, turning the routes of IB-MoE into biological hypotheses. Decision-curve analysis and a reader study will quantify how the predictions change treatment decisions.

\section{Conclusion}
\label{sec:conclusion}

Molecular profiling guides the treatment of breast cancer, but many centres cannot run it for every patient, whereas pretreatment DCE-MRI is already part of routine care. MOST uses paired multi-omics only during development and deploys a student that needs a single pretreatment DCE-MRI scan. From this scan, one student predicts molecular subtype, response to neoadjuvant therapy and distant recurrence risk. On six test sets from two trials and three hospitals, it reached a mean score of 0.793 over the six endpoints and a DRFS C-index of 0.719, against 0.663 and 0.522 for CLAT, the state-of-the-art DCE-MRI-only method. MOST may therefore offer an imaging-only alternative for clinical settings where molecular testing is unavailable, delayed or too costly, pending prospective validation.

The training paradigm also gives a way to reuse molecular data that trials have already collected. It treats a teacher as good when its student can learn from it, and acts on this by learning broadly and teaching selectively at three points. SRT keeps part of the teacher's evidence in the modality the student will see, IB-MoE transmits only the knowledge that DCE-MRI can reach and each endpoint needs, and SMG guides a patient only where a teacher that has not seen this patient is right. One student then serves all endpoints, so a centre deploys and maintains a single model. The same three decisions may extend to other settings in which a richer modality is available during development but not at deployment, which remains to be tested.

\section*{Acknowledgments}
We thank the investigators and patients of the I-SPY2, ACRIN 6698 and I-SPY1 trials and of the four private datasets. This work was supported by the Research Grants Council (RGC) Theme-based Research Scheme (Project No.~\mbox{T45-401/22-N}) and by internal grants from The Hong Kong Polytechnic University (PolyU) under the University Grants Committee (UGC) through the Research Institute for Intelligent Wearable Systems (RI-IWEAR), including the Seed Funding Scheme (Project No.~P0057784, Jing Cai) and the Seed Funding Scheme (Project No.~P0060015, Jing Cai), and the Start-up Fund for Research Assistant Professors (RAPs) under the Strategic Hiring Scheme (Project No.~P0063589, Xinzhi Teng).

\FloatBarrier

\bibliographystyle{unsrtnat}
\bibliography{references}

\clearpage


\section*{Supplementary material}

# Supplementary Note 1 | Design of the hyper-parameter sensitivity analysis

**Protocol.** Each hyper-parameter was varied one at a time around the value used in MOST, with every other hyper-parameter fixed at the values in Supplementary Table 1. Each configuration was trained from scratch with three random seeds on the same $K$ folds of I-SPY2 ($n = 717$), and the student was evaluated on the same test sets as in the main text: the six test sets ($n = 1{,}303$; patients with an unknown label are excluded for that endpoint, as listed in Table 2 of the main text) for HR, HER2, the receptor four-class subtype and pCR, and ACRIN 6698 for PAM50 ($n = 262$) and DRFS (59 patients with follow-up, 13 events). We report the mean and standard deviation (SD) over seeds. Mean denotes the mean over the six endpoints, that is, the five AUCs and the DRFS C-index. The weight $\beta_2$ of the reachability term, the weight floor $w_{\text{min}}$ and the number of folds $K$ are reported in Tables 6 and 7 of the main text, and are included in Supplementary Fig. 1 for completeness.

**Choice of the ranges.** The ranges cover the values at which each term is expected to become too weak to act and too strong to leave the rest of the objective intact. For $\rho$, a small fraction leaves the teacher's dominant features in place, and a large fraction removes enough of the input to lower the teacher's own accuracy. For $E$, too few experts force the subtype, response and survival endpoints to share routes. For $(\alpha, \eta)$, the sweep separates decision guidance ($\eta = 0$) from routed-feature guidance ($\alpha = 0$). For $H$, we compared horizons of 2 and 3 years and report the fraction of training patients censored before each horizon, because these patients are not guided on DRFS (Eq. 20).

**Auxiliary measurements.**

- Teacher AUC: mean AUC of the fold teachers on their held-out folds with the full input.
- $R_{\text{MRI}}$: share of the teacher's saliency that falls on DCE-MRI features (Eq. 10), averaged over training patients.
- Gate separation: Jensen–Shannon distance between the mean gate distribution of the four subtype endpoints and that of pCR and DRFS, averaged over patients (0, identical routes; 1, disjoint routes).
- Active dims: number of bottleneck dimensions whose mean KL divergence from the prior exceeds 0.01 nats.
- Median $R^2$: median out-of-fold ridge $R^2$ of the code dimensions predicted from the student's DCE-MRI features, as in Fig. 4c of the main text.
- Censored before $H$ and events by $H$: computed on the 180 I-SPY2 training patients with DRFS follow-up.
- Mean $w_K$: mean distillation weight over patient–endpoint pairs on which the held-out teacher is correct.

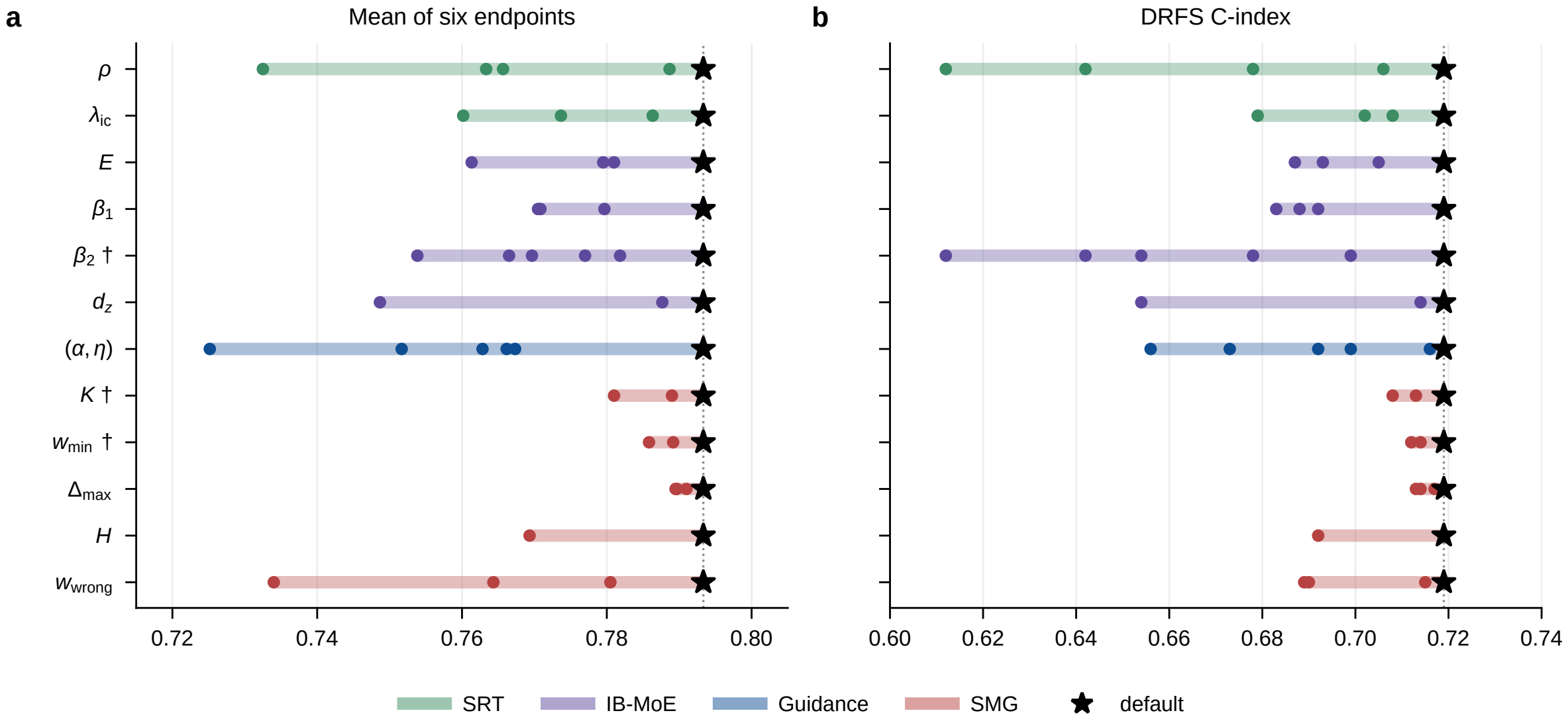


**Supplementary Fig. 1 | Sensitivity of MOST to every hyper-parameter.** Each row shows the tested values of one hyper-parameter, with all others fixed at the values in Supplementary Table 1. Dots are seed means; the shaded bar spans the lowest to the highest value; the star marks the value used in MOST; the dotted line marks MOST. **a**, Mean over the six endpoints (five AUCs and the DRFS C-index). **b**, DRFS C-index on ACRIN 6698 (59 patients with follow-up, 13 events). Colours give the module: SRT (green), IB-MoE (purple), guidance weights (blue) and SMG (red). †, sweeps reported in Tables 6 and 7 of the main text. The six-endpoint mean stayed within 0.015 of MOST across the tested ranges of $\Delta_{\max}$, $w_{\min}$ and $K$. It fell most when the balance of $\alpha$ and $\eta$ was changed (by up to 0.068), and along $\rho$ (0.061), $w_{\mathrm{wrong}}$ (0.059) and $d_z$ (0.044). DRFS fell most along $\rho$ and $\beta_2$ (to 0.612 for both), followed by $d_z$ and the balance of $\alpha$ and $\eta$.

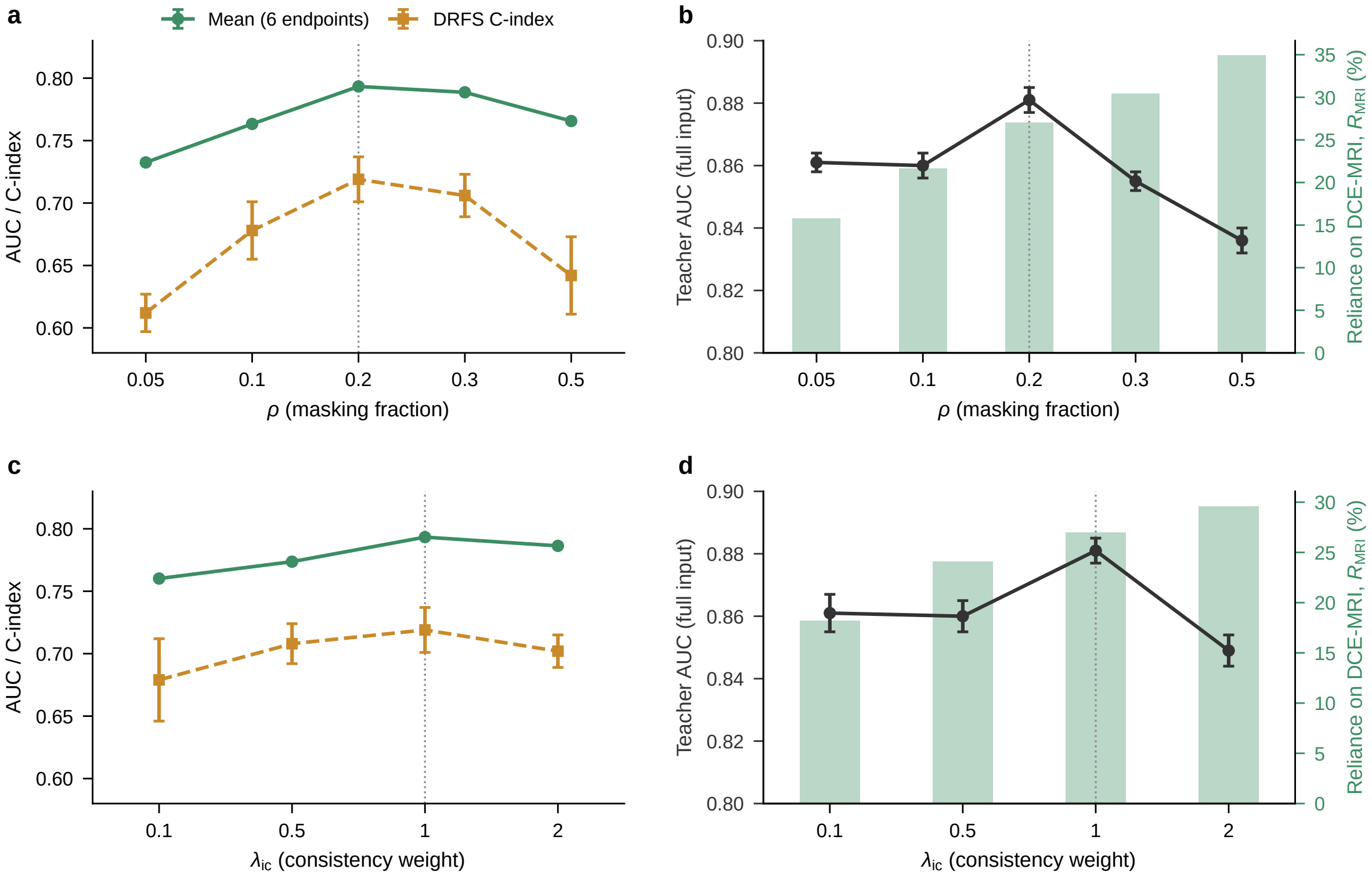


**Supplementary Fig. 2 | Sensitivity of the Saliency-Regularized Teacher to the masking fraction $\rho$ and the consistency weight $\lambda_{\text{ic}}$.** **a**, Student six-endpoint mean and DRFS C-index against $\rho$. **b**, Full-input AUC of the teacher (line, left axis) and its reliance on DCE-MRI, $R_{\text{MRI}}$ (bars, right axis), against $\rho$. A masking fraction of 5% left the teacher's dominant omics features in place, and its student had a six-endpoint mean of 0.733, below the student trained without SRT (0.754; Table 5 of the main text); masking 50% raised $R_{\text{MRI}}$ further but lowered the teacher's own AUC, and the student lost the gain. **c**, **d**, The same measurements against $\lambda_{\text{ic}}$. Error bars, SD over three seeds. The dotted line marks the value used in MOST. Test sets as in Supplementary Fig. 1.

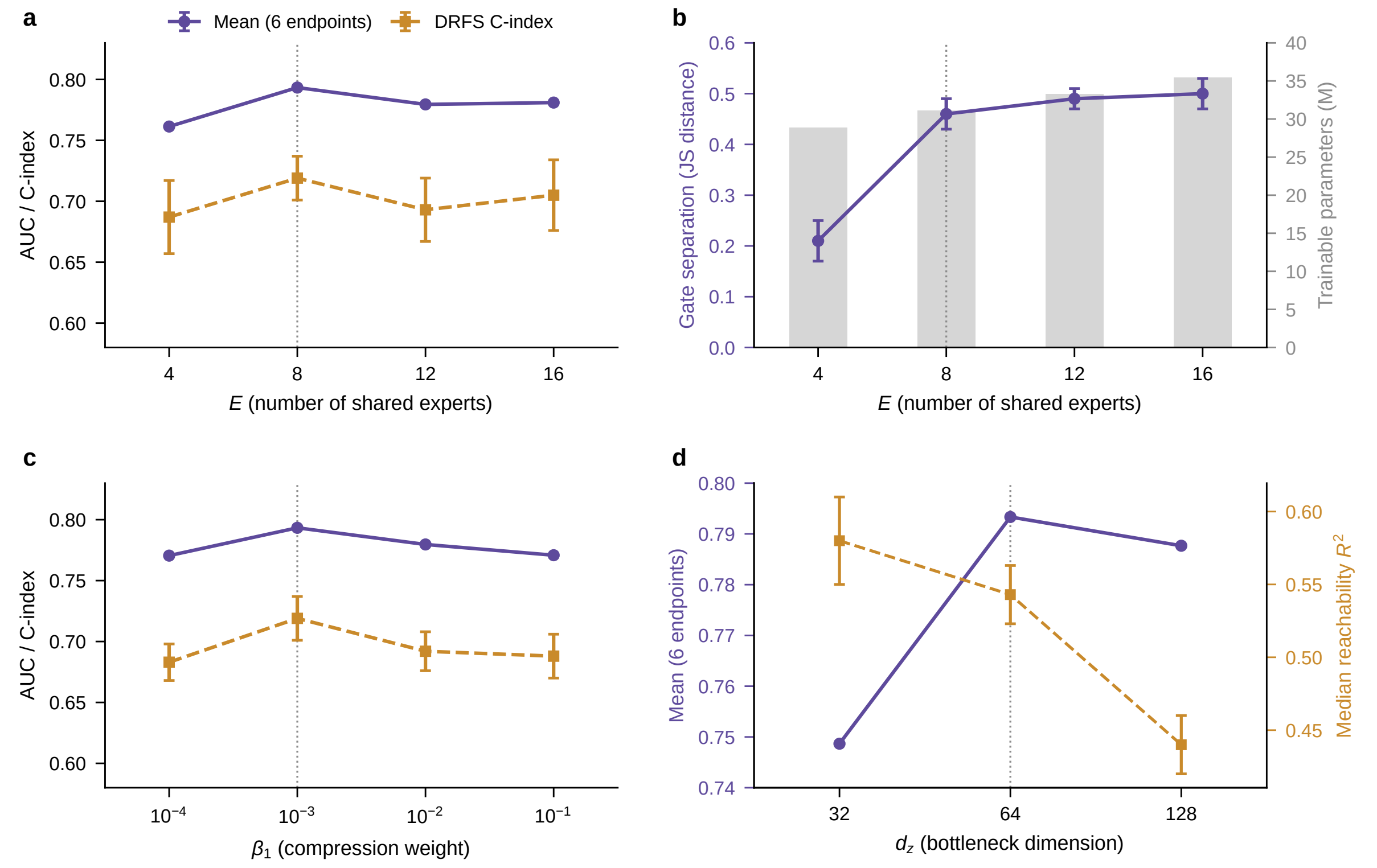


**Supplementary Fig. 3 | Sensitivity of IB-MoE to the number of shared experts $E$, the compression weight $\beta_1$ and the code dimension $d_z$.** **a**, Student six-endpoint mean and DRFS C-index against $E$. **b**, Separation between the routes of the subtype endpoints and those of pCR and DRFS (line, left axis; Jensen–Shannon distance of the mean gate distributions) and number of trainable student parameters (bars, right axis). With four experts the endpoint families shared most routes and DRFS dropped; beyond eight experts the separation saturated, the six-endpoint mean fell to 0.780–0.781 and the parameters kept growing. **c**, Student six-endpoint mean and DRFS C-index against $\beta_1$. Strong compression ($\beta_1 = 10^{-1}$) removed label information and lowered DRFS. **d**, Student six-endpoint mean (line, left axis) and median reachability $R^2$ of the code (dashed, right axis) against $d_z$. Larger codes were harder to predict from DCE-MRI. Error bars, SD over three seeds. The dotted line marks the value used in MOST.

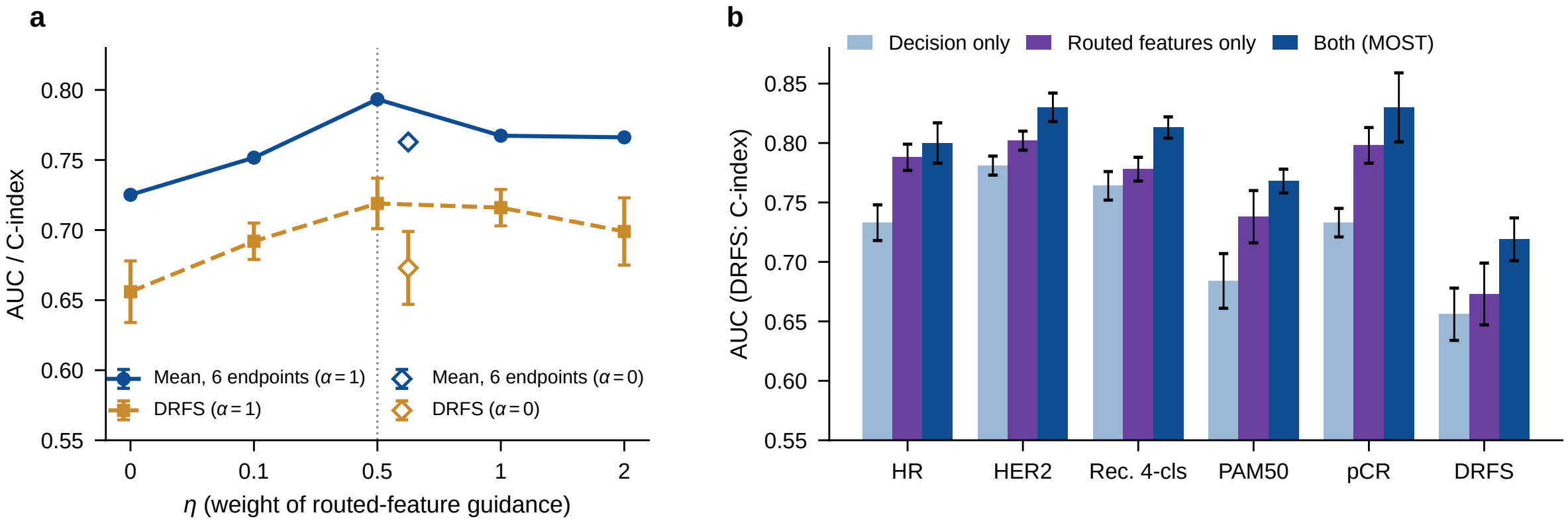


**Supplementary Fig. 4 | Decision guidance and routed-feature guidance.** The guidance term is $\mathcal{L}^{t}_{\text{guide}} = \alpha \mathcal{L}^{t}_{\text{KD}} + \eta \mathcal{L}^{t}_{\text{feat}}$ (Eq. 21). **a**, Student six-endpoint mean and DRFS C-index against $\eta$ with $\alpha = 1$ (filled markers), and with routed-feature guidance alone ($\alpha = 0$, $\eta = 0.5$; open diamonds). **b**, Per-endpoint performance with decision guidance only ($\alpha = 1$, $\eta = 0$), routed-feature guidance only ($\alpha = 0$, $\eta = 0.5$) and both (MOST). Routed-feature guidance alone outperformed decision guidance alone on every endpoint, and the two together gave the highest value on every endpoint. Error bars, SD over three seeds.

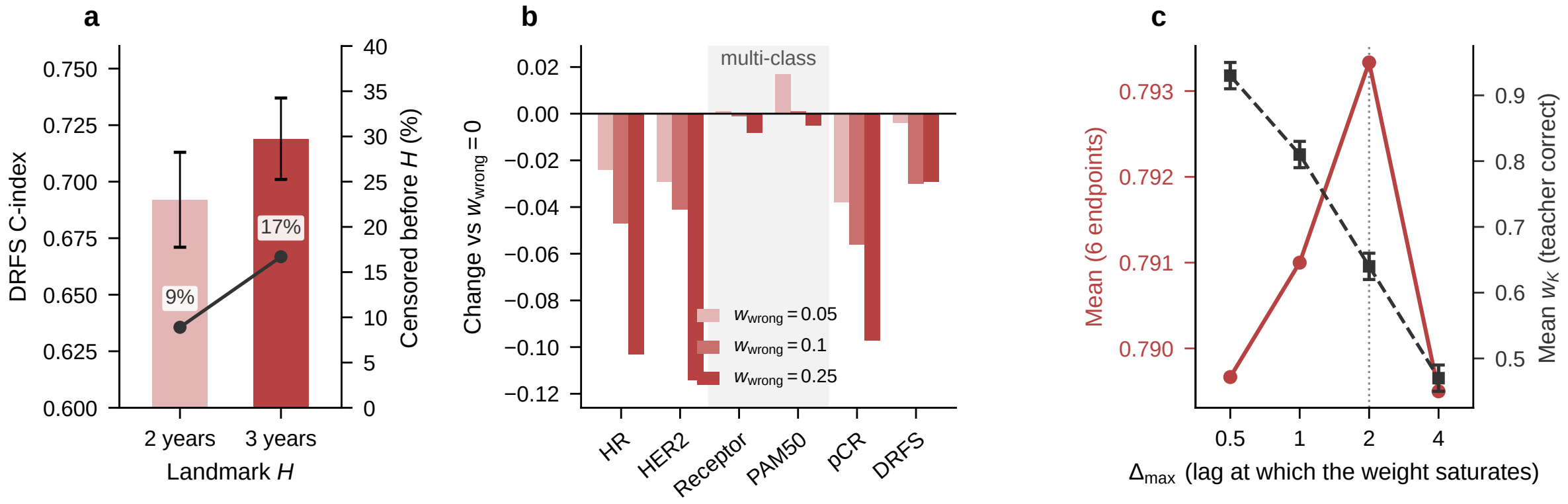


**Supplementary Fig. 5 | Sensitivity of Semiparametric Margin-Calibrated Gating to the DRFS landmark $H$, the weight $w_{\text{wrong}}$ on patients that the held-out teacher misclassifies and the saturation lag $\Delta_{\text{max}}$.** **a**, DRFS C-index (bars, left axis) and fraction of the I-SPY2 training patients with DRFS follow-up ($n = 180$) censored before $H$ (line, right axis) for $H$ of 2 and 3 years. A 2-year horizon left fewer events to separate patients (13 against 19) and lowered the DRFS C-index to 0.692. **b**, Change in each endpoint relative to $w_{\text{wrong}} = 0$. A positive weight lowered HR, HER2, pCR and DRFS at every value tested, by up to 0.114 (HER2 at $w_{\text{wrong}} = 0.25$). The two multi-class endpoints (shaded) behaved differently: PAM50 rose by 0.017 at $w_{\text{wrong}} = 0.05$, and the receptor subtype changed by at most 0.008. **c**, Student six-endpoint mean (line, left axis) and mean distillation weight on teacher-correct pairs (dashed, right axis) against $\Delta_{\text{max}}$. Error bars, SD over three seeds. The dotted line marks the value used in MOST.

**Supplementary Table 1 | Hyper-parameters of MOST: values used and values tested.** Equation numbers refer to the main text.

| Module | Symbol | Role | Eq. | Value used | Values tested |
|---|---|---|---|---|---|
| SRT | $\rho$ | Fraction of features masked per modality | 7 | 0.2 | 0.05, 0.1, 0.2, 0.3, 0.5 |
| | $\lambda_{\text{ic}}$ | Weight of the interventional consistency loss | 9 | 1.0 | 0.1, 0.5, 1, 2 |
| IB-MoE | $\beta_1$ | Weight of the compression term | 12 | $10^{-3}$ | $10^{-4}$, $10^{-3}$, $10^{-2}$, $10^{-1}$ |
| | $\beta_2$ | Weight of the reachability term | 12 | 0.1 | 0, 0.01, 0.05, 0.1, 0.5, 1 (main text) |
| | $d_z$ | Dimension of the bottleneck code | 11 | 64 | 32, 64, 128 |
| | $E$ | Number of shared experts | 13 | 8 | 4, 8, 12, 16 |
| Guidance | $\alpha$ | Weight of decision guidance $\mathcal{L}_{\text{KD}}$ | 21 | 1.0 | 0, 1 |
| | $\eta$ | Weight of routed-feature guidance $\mathcal{L}_{\text{feat}}$ | 21 | 0.5 | 0, 0.1, 0.5, 1, 2 |
| SMG | $K$ | Number of cross-fitting folds | 16 | 5 | 3, 5, 10 (main text) |
| | $w_{\text{min}}$ | Weight floor on teacher-correct pairs | 18 | 0.25 | 0, 0.25, 0.5 (main text) |
| | $\Delta_{\text{max}}$ | Teacher–student lag at which the weight saturates | 18 | 2.0 | 0.5, 1, 2, 4 |
| | $w_{\text{wrong}}$ | Weight when the held-out teacher is wrong | 18 | 0 | 0, 0.05, 0.1, 0.25 |
| | $\kappa$ | Distillation temperature | 19 | 2 | Not tuned |
| | $H$ | Landmark horizon of the DRFS gate | 20 | 3 years | 2, 3 years |
| Training | | Optimizer | n/a | AdamW, weight decay 0.05 | Not tuned |
| | | Learning rate, teacher / distillation | n/a | $10^{-4}$ / $2 \times 10^{-4}$ | Not tuned |
| | | Epochs, teacher / distillation | n/a | 200 / 150 | Not tuned |
| | | Total batch size | n/a | 32 | Not tuned |
| | | Hardware | n/a | 4 $\times$ H800, 80 GB | n/a |
| | | Random seeds per configuration | n/a | 3 | Not tuned |

$w_{\text{wrong}}$ is fixed to 0 by the definition of the gate in Eq. 18; the sweep tests this choice. Fold teachers and the student used the same optimizer, batch size and hardware (main text, Section 4.3).

**Supplementary Table 2 | Masking fraction $\rho$ of SRT (Eq. 7).**

| Setting | HR | HER2 | Receptor 4-cls | PAM50 | pCR | DRFS | Mean | Teacher AUC | $R_{\text{MRI}}$ (%) |
|---|---|---|---|---|---|---|---|---|---|
| $\rho$ = 0.05 | 0.772±0.028 | 0.761±0.021 | 0.761±0.013 | 0.731±0.023 | 0.758±0.011 | 0.612±0.015 | 0.733 | 0.861±0.003 | 15.8±1.1 |
| $\rho$ = 0.1 | 0.786±0.023 | 0.796±0.039 | 0.793±0.015 | 0.746±0.017 | 0.781±0.007 | 0.678±0.023 | 0.763 | 0.860±0.004 | 21.6±0.8 |
| $\rho$ = 0.2 (MOST) | **0.800±0.017** | **0.830±0.012** | **0.813±0.009** | **0.768±0.011** | **0.830±0.029** | **0.719±0.018** | **0.793** | **0.881±0.004** | **27.0±1.2** |
| $\rho$ = 0.3 | 0.799±0.010 | 0.827±0.011 | 0.809±0.012 | 0.762±0.012 | 0.829±0.010 | 0.706±0.017 | 0.789 | 0.855±0.003 | 30.4±1.3 |
| $\rho$ = 0.5 | 0.794±0.015 | 0.818±0.015 | 0.787±0.013 | 0.743±0.010 | 0.810±0.012 | 0.642±0.031 | 0.766 | 0.836±0.004 | 34.9±1.6 |

Values are mean ± SD over three seeds. AUC for HR, HER2, the receptor four-class subtype (Receptor 4-cls) and pCR on the six test sets (patients with a known label; Table 2 of the main text), and for PAM50 on ACRIN 6698 ($n = 262$); C-index for DRFS on the 59 ACRIN 6698 patients with follow-up. Mean is the mean over the six endpoints (five AUCs and the DRFS C-index), computed per seed and then averaged. All other hyper-parameters were fixed at the values in Supplementary Table 1. Bold, setting used in MOST. Teacher AUC, mean full-input AUC of the fold teachers on their held-out folds. $R_{\text{MRI}}$, share of the teacher's saliency on DCE-MRI features (Eq. 10).

**Supplementary Table 3 | Consistency weight $\lambda_{\text{ic}}$ of SRT (Eq. 9).**

| Setting | HR | HER2 | Receptor 4-cls | PAM50 | pCR | DRFS | Mean | Teacher AUC | $R_{\text{MRI}}$ (%) |
|---|---|---|---|---|---|---|---|---|---|
| $\lambda_{\text{ic}}$ = 0.1 | 0.783±0.026 | 0.799±0.019 | 0.782±0.017 | 0.734±0.013 | 0.784±0.018 | 0.679±0.033 | 0.760 | 0.861±0.006 | 18.2±1.1 |
| $\lambda_{\text{ic}}$ = 0.5 | 0.786±0.015 | 0.803±0.017 | 0.778±0.021 | 0.751±0.016 | 0.816±0.017 | 0.708±0.016 | 0.774 | 0.860±0.005 | 24.1±1.6 |
| $\lambda_{\text{ic}}$ = 1 (MOST) | **0.800±0.017** | **0.830±0.012** | **0.813±0.009** | **0.768±0.011** | **0.830±0.029** | **0.719±0.018** | **0.793** | **0.881±0.004** | **27.0±1.2** |
| $\lambda_{\text{ic}}$ = 2 | 0.795±0.009 | 0.829±0.011 | 0.807±0.014 | 0.760±0.010 | 0.825±0.006 | 0.702±0.013 | 0.786 | 0.849±0.005 | 29.6±1.6 |

Values are mean ± SD over three seeds. AUC for HR, HER2, the receptor four-class subtype (Receptor 4-cls) and pCR on the six test sets (patients with a known label; Table 2 of the main text), and for PAM50 on ACRIN 6698 ($n = 262$); C-index for DRFS on the 59 ACRIN 6698 patients with follow-up. Mean is the mean over the six endpoints (five AUCs and the DRFS C-index), computed per seed and then averaged. All other hyper-parameters were fixed at the values in Supplementary Table 1. Bold, setting used in MOST. Teacher AUC and $R_{\text{MRI}}$ as in Supplementary Table 2.

**Supplementary Table 4 | Number of shared experts $E$ (Eq. 13).**

| Setting | HR | HER2 | Receptor 4-cls | PAM50 | pCR | DRFS | Mean | Trainable params (M) | Gate separation |
|---|---|---|---|---|---|---|---|---|---|
| $E$ = 4 | 0.783±0.022 | 0.815±0.017 | 0.778±0.007 | 0.726±0.018 | 0.779±0.012 | 0.687±0.030 | 0.761 | 28.9 | 0.21±0.04 |
| $E$ = 8 (MOST) | **0.800±0.017** | **0.830±0.012** | **0.813±0.009** | **0.768±0.011** | **0.830±0.029** | **0.719±0.018** | **0.793** | **31.1** | **0.46±0.03** |
| $E$ = 12 | 0.791±0.009 | 0.818±0.006 | 0.802±0.012 | 0.745±0.013 | 0.828±0.008 | 0.693±0.026 | 0.780 | 33.3 | 0.49±0.02 |
| $E$ = 16 | 0.793±0.011 | 0.802±0.018 | 0.810±0.012 | 0.749±0.021 | 0.827±0.010 | 0.705±0.029 | 0.781 | 35.5 | 0.50±0.03 |

Values are mean ± SD over three seeds. AUC for HR, HER2, the receptor four-class subtype (Receptor 4-cls) and pCR on the six test sets (patients with a known label; Table 2 of the main text), and for PAM50 on ACRIN 6698 ($n$ = 262); C-index for DRFS on the 59 ACRIN 6698 patients with follow-up. Mean is the mean over the six endpoints (five AUCs and the DRFS C-index), computed per seed and then averaged. All other hyper-parameters were fixed at the values in Supplementary Table 1. Bold, setting used in MOST. Trainable params, number of trainable student parameters. Gate separation, Jensen–Shannon distance between the mean gate distribution of the subtype endpoints and that of pCR and DRFS.

**Supplementary Table 5 | Compression weight $\beta_1$ of the bottleneck (Eq. 12).**

| Setting | HR | HER2 | Receptor 4-cls | PAM50 | pCR | DRFS | Mean | Active dims | Median $R^2$ |
|---|---|---|---|---|---|---|---|---|---|
| $\beta_1$ = 0.0001 | 0.783±0.013 | 0.816±0.011 | 0.792±0.008 | 0.743±0.011 | 0.806±0.006 | 0.683±0.015 | 0.771 | 61±2 | 0.490±0.013 |
| $\beta_1$ = 0.001 (MOST) | **0.800±0.017** | **0.830±0.012** | **0.813±0.009** | **0.768±0.011** | **0.830±0.029** | **0.719±0.018** | **0.793** | **52±2** | **0.543±0.025** |
| $\beta_1$ = 0.01 | 0.786±0.006 | 0.829±0.007 | 0.818±0.013 | 0.734±0.019 | 0.819±0.011 | 0.692±0.016 | 0.780 | 37±1 | 0.550±0.021 |
| $\beta_1$ = 0.1 | 0.792±0.009 | 0.817±0.006 | 0.790±0.014 | 0.727±0.017 | 0.811±0.012 | 0.688±0.018 | 0.771 | 14±2 | 0.590±0.031 |

Values are mean ± SD over three seeds. AUC for HR, HER2, the receptor four-class subtype (Receptor 4-cls) and pCR on the six test sets (patients with a known label; Table 2 of the main text), and for PAM50 on ACRIN 6698 ($n$ = 262); C-index for DRFS on the 59 ACRIN 6698 patients with follow-up. Mean is the mean over the six endpoints (five AUCs and the DRFS C-index), computed per seed and then averaged. All other hyper-parameters were fixed at the values in Supplementary Table 1. Bold, setting used in MOST. Active dims, number of code dimensions whose KL divergence from the prior exceeds 0.01 nats. Median $R^2$, median out-of-fold ridge $R^2$ of the code from the student’s DCE-MRI features.

**Supplementary Table 6 | Dimension $d_z$ of the bottleneck code (Eq. 11).**

| Setting | HR | HER2 | Receptor 4-cls | PAM50 | pCR | DRFS | Mean | Median $R^2$ |
|---|---|---|---|---|---|---|---|---|
| $d_z$ = 32 | 0.768±0.018 | 0.783±0.012 | 0.786±0.013 | 0.738±0.013 | 0.763±0.011 | 0.654±0.021 | 0.749 | 0.580±0.033 |
| $d_z$ = 64 (MOST) | **0.800±0.017** | **0.830±0.012** | **0.813±0.009** | **0.768±0.011** | **0.830±0.029** | **0.719±0.018** | **0.793** | **0.543±0.025** |
| $d_z$ = 128 | 0.789±0.013 | 0.817±0.009 | 0.811±0.008 | 0.767±0.016 | 0.828±0.007 | 0.714±0.019 | 0.788 | 0.440±0.021 |

Values are mean ± SD over three seeds. AUC for HR, HER2, the receptor four-class subtype (Receptor 4-cls) and pCR on the six test sets (patients with a known label; Table 2 of the main text), and for PAM50 on ACRIN 6698 ($n = 262$); C-index for DRFS on the 59 ACRIN 6698 patients with follow-up. Mean is the mean over the six endpoints (five AUCs and the DRFS C-index), computed per seed and then averaged. All other hyper-parameters were fixed at the values in Supplementary Table 1. Bold, setting used in MOST. Median $R^2$ as in Supplementary Table 5.

**Supplementary Table 7 | Weights $\alpha$ and $\eta$ of decision and routed-feature guidance (Eq. 21).**

| Setting | HR | HER2 | Receptor 4-cls | PAM50 | pCR | DRFS | Mean |
|---|---|---|---|---|---|---|---|
| $\alpha = 1,\ \eta = 0$ | 0.733±0.015 | 0.781±0.008 | 0.764±0.012 | 0.684±0.023 | 0.733±0.012 | 0.656±0.022 | 0.725 |
| $\alpha = 1,\ \eta = 0.1$ | 0.754±0.010 | 0.794±0.011 | 0.776±0.017 | 0.726±0.021 | 0.768±0.008 | 0.692±0.013 | 0.752 |
| $\alpha = 1,\ \eta = 0.5$ (MOST) | **0.800±0.017** | **0.830±0.012** | **0.813±0.009** | **0.768±0.011** | **0.830±0.029** | **0.719±0.018** | **0.793** |
| $\alpha = 1,\ \eta = 1$ | 0.770±0.021 | 0.782±0.010 | 0.801±0.014 | 0.742±0.014 | 0.793±0.006 | 0.716±0.013 | 0.767 |
| $\alpha = 1,\ \eta = 2$ | 0.775±0.019 | 0.793±0.013 | 0.797±0.011 | 0.732±0.023 | 0.801±0.009 | 0.699±0.024 | 0.766 |
| $\alpha = 0,\ \eta = 0.5$ | 0.788±0.011 | 0.802±0.008 | 0.778±0.010 | 0.738±0.022 | 0.798±0.015 | 0.673±0.026 | 0.763 |

Values are mean ± SD over three seeds. AUC for HR, HER2, the receptor four-class subtype (Receptor 4-cls) and pCR on the six test sets (patients with a known label; Table 2 of the main text), and for PAM50 on ACRIN 6698 ($n = 262$); C-index for DRFS on the 59 ACRIN 6698 patients with follow-up. Mean is the mean over the six endpoints (five AUCs and the DRFS C-index), computed per seed and then averaged. All other hyper-parameters were fixed at the values in Supplementary Table 1. Bold, setting used in MOST. $\alpha = 1,\ \eta = 0$: decision guidance only. $\alpha = 0,\ \eta = 0.5$: routed-feature guidance only.

**Supplementary Table 8 | Landmark horizon $H$ of the DRFS gate (Eq. 20).**

| Setting | HR | HER2 | Receptor 4-cls | PAM50 | pCR | DRFS | Mean | Censored before $H$ (%) | Events by $H$ ($n$) |
|---|---|---|---|---|---|---|---|---|---|
| $H$ = 2 years | 0.778±0.009 | 0.813±0.008 | 0.793±0.010 | 0.727±0.015 | 0.813±0.013 | 0.692±0.021 | 0.769 | 8.9 | 13 |
| $H$ = 3 years (MOST) | **0.800±0.017** | **0.830±0.012** | **0.813±0.009** | **0.768±0.011** | **0.830±0.029** | **0.719±0.018** | **0.793** | **16.7** | **19** |

Values are mean ± SD over three seeds. AUC for HR, HER2, the receptor four-class subtype (Receptor 4-cls) and pCR on the six test sets (patients with a known label; Table 2 of the main text), and for PAM50 on ACRIN 6698 ($n = 262$); C-index for DRFS on the 59 ACRIN 6698 patients with follow-up. Mean is the mean over the six endpoints (five AUCs and the DRFS C-index), computed per seed and then averaged. All other hyper-parameters were fixed at the values in Supplementary Table 1. Bold, setting used in MOST. Censored before $H$ and events by $H$ were computed on the 180 I-SPY2 training patients with DRFS follow-up; patients censored before $H$ receive no DRFS guidance ($\gamma = 0$).

**Supplementary Table 9 | Distillation weight $w_{\text{wrong}}$ on patient–endpoint pairs that the held-out teacher misclassifies.**

| Setting | HR | HER2 | Receptor 4-cls | PAM50 | pCR | DRFS | Mean |
|---|---|---|---|---|---|---|---|
| $w_{\text{wrong}} = 0$ (MOST) | **0.800±0.017** | **0.830±0.012** | **0.813±0.009** | **0.768±0.011** | **0.830±0.029** | **0.719±0.018** | **0.793** |
| $w_{\text{wrong}} = 0.05$ | 0.776±0.007 | 0.801±0.017 | 0.814±0.015 | 0.785±0.016 | 0.792±0.007 | 0.715±0.022 | 0.781 |
| $w_{\text{wrong}} = 0.1$ | 0.753±0.011 | 0.789±0.012 | 0.812±0.008 | 0.769±0.020 | 0.774±0.009 | 0.689±0.016 | 0.764 |
| $w_{\text{wrong}} = 0.25$ | 0.697±0.013 | 0.716±0.014 | 0.805±0.013 | 0.763±0.026 | 0.733±0.013 | 0.690±0.032 | 0.734 |

Values are mean ± SD over three seeds. AUC for HR, HER2, the receptor four-class subtype (Receptor 4-cls) and pCR on the six test sets (patients with a known label; Table 2 of the main text), and for PAM50 on ACRIN 6698 ($n = 262$); C-index for DRFS on the 59 ACRIN 6698 patients with follow-up. Mean is the mean over the six endpoints (five AUCs and the DRFS C-index), computed per seed and then averaged. All other hyper-parameters were fixed at the values in Supplementary Table 1. Bold, setting used in MOST. MOST sets this weight to 0 (Eq. 18).


\end{document}